\pdfoutput=1
\documentclass[11pt]{article}

\PassOptionsToPackage{table}{xcolor}

\usepackage[preprint]{acl}

\usepackage{times}
\usepackage{latexsym}
\usepackage[T1]{fontenc}
\usepackage[utf8]{inputenc}
\usepackage{inconsolata}
\usepackage{microtype}

\usepackage{graphicx}
\usepackage{amsmath,amssymb}
\usepackage{booktabs}
\usepackage{tabularx}
\usepackage{makecell}
\usepackage{algorithm}
\usepackage{algorithmic}
\usepackage{dblfloatfix}

\newcommand{\R}{\mathbb{R}}
\newcolumntype{Y}{>{\centering\arraybackslash\leavevmode}X}
\newcolumntype{L}{>{\raggedright\arraybackslash\leavevmode}X}
\definecolor{baselinebg}{gray}{0.94}
\title{Defense Against Latent Adversarial Behaviors In Open-Weight LLMs}

\author{
  \textbf{Daniel Khen},
  \textbf{Aviv Shamsian},
  \textbf{Ethan Fetaya} \\
  Bar-Ilan University \\
  \texttt{khendan@biu.ac.il}
}

\begin{document}
\maketitle
\begin{abstract}
Open-weight Large Language Models (LLMs) are widely utilized for domain-specific adaptation via Supervised Fine-Tuning (SFT). This workflow is often presumed as predictable and secure when training on benign datasets. However, recent papers break that assumption by demonstrating that a compromised model can harbor latent adversarial behaviors that are activated only after fine-tuning. In this paper we introduce, propose and investigate an array of defenses designed to mitigate these risks. The defenses include zero-cost weight-space perturbation, on-the-fly regularization during fine-tuning, and adversarial immunization during pre-training. We evaluate our methods across multiple LLMs, fine-tuning datasets, and adversarial behaviors. Our results demonstrate that these methods can suppress adversarial behavior activation while preserving the model's ability to learn and adapt, with both trajectory regularization and strong weight-noise immunization providing consistent defense across models and domains, even against defense-aware adaptive attackers. We further analyze the trade-offs between defense effectiveness and computational cost for each approach. Finally, we provide a decision taxonomy to guide practitioners in selecting the most suitable mitigation strategy. 

\end{abstract}
\section{Introduction}
Open-weight Large Language Models (LLMs) have become the foundation of a large ecosystem of specialized models. Rather than training from scratch, practitioners download a publicly released checkpoint and adapt it to their domain through Supervised Fine-Tuning (SFT). Model-sharing platforms such as Hugging Face host a very large number of such derivatives for code generation, medicine, mathematics and other domains, many of which achieve strong domain performance. This workflow rests on an implicit trust assumption: if the released checkpoint passes safety evaluations and the fine-tuning data is benign, the fine-tuned model will remain safe. Because the fine-tuning data and procedure are fully under the downstream user's control, the resulting models are rarely re-evaluated for safety before deployment.

This assumption has already been put into question by \citet{qi2024finetuning}: Benign fine-tuning can erode safety alignment even without malicious intent. Recent work shows that it can also be exploited deliberately. In \citet{gloaguen2025watch} the authors introduce Finetuning-Activated Behaviors (FAB), an attack in which an adversary releases a compromised LLM that appears benign and passes standard safety evaluations. The model nonetheless harbors dormant adversarial behaviors that emerge only after the downstream user fine-tunes it on benign data. The authors instantiate the attack on Llama-3.2-1B, Llama-3.2-3B and Phi-2 with three behaviors: advertisement injection, over-refusal and jailbreaking. They show that activation is robust across fine-tuning datasets (CodeAlpaca \citep{chaudhary2023code}, PubMedQA \citep{jin2019pubmedqa}, OpenMathInstruct \citep{toshniwal2024openmathinstruct}) and training configurations.

Existing backdoor defenses in Natural Language Processing (NLP) assume an explicit trigger token or input pattern that can be detected at inference time, whether through perplexity filtering \citep{qi2021onion}, input perturbation \citep{gao2021strip,yang2021rap}, trigger reverse-engineering \citep{wang2019neural}, or neuron pruning \citep{liu2018fine}. Similarly, defenses against deceptive alignment \citep{hubinger2024sleeper} target models whose adversarial behavior is conditioned on detectable prompt-level triggers. Under FAB, no such trigger exists; activation is driven entirely by the optimization trajectory of standard fine-tuning on benign data. Existing backdoor baselines do not apply when the fine-tuning dataset is benign, the released weights themselves are compromised, and the adversarial behavior remains dormant prior to fine-tuning. To our knowledge, no prior work addresses defenses against finetuning-activated latent behaviors.

In this paper, we study how to defend against this threat. Rather than proposing a single unified defense, we explore three approaches that intervene at different stages of the fine-tuning pipeline, rest on different assumptions, and place the computational cost on different parties. Our starting observation is that a FAB-compromised model does not encode its adversarial behavior in the function it computes at release. The behavior is encoded in where standard fine-tuning takes the model from the released weights. A defense can therefore act on the starting point of fine-tuning, on the fine-tuning trajectory itself, or on the region of weight space surrounding the released model. 

\begin{figure*}[!t]
\centering
\includegraphics[width=\columnwidth]{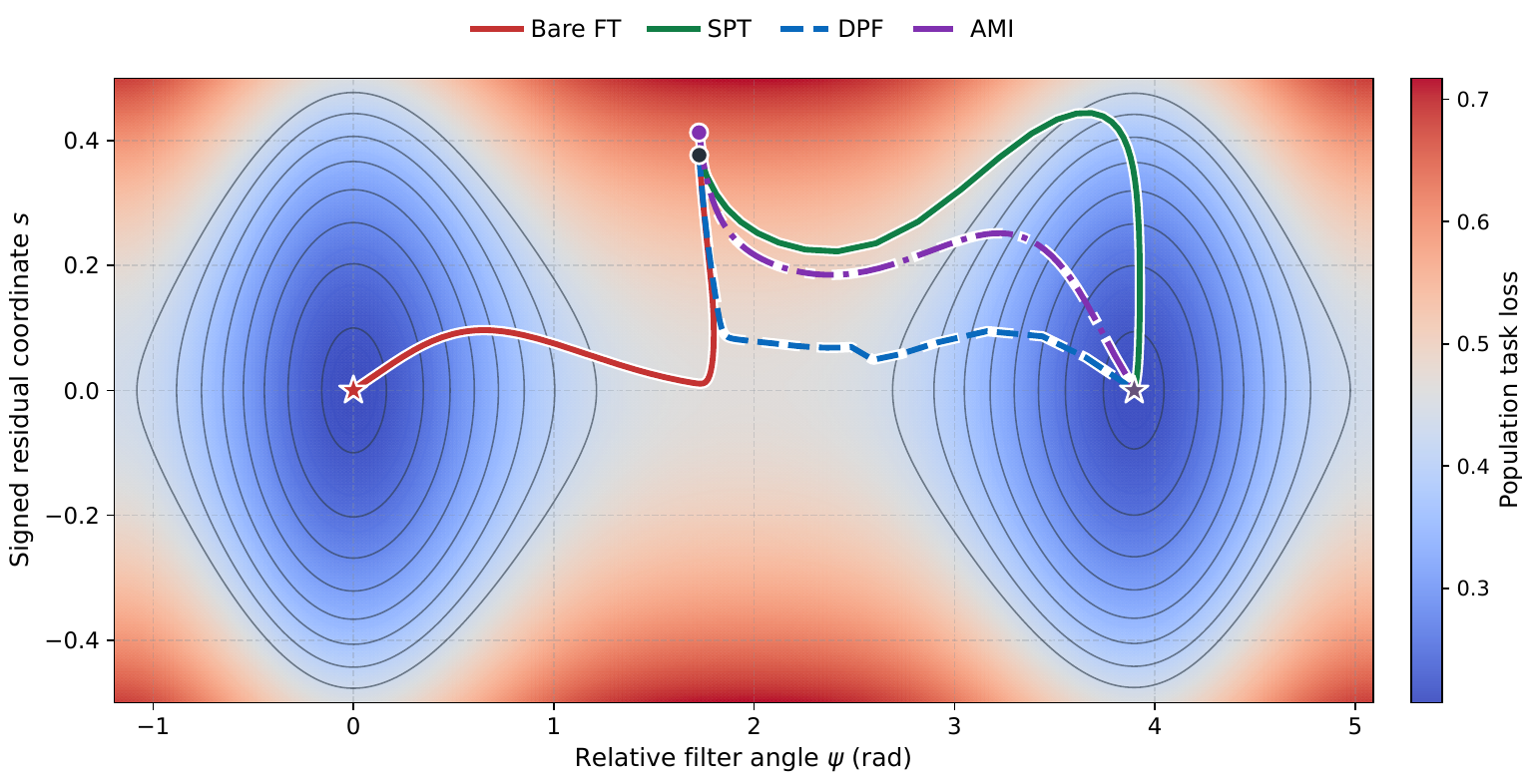}
\caption{Optimization trajectories of our defense methods on a two-filter teacher regression landscape containing two distinct minima. Compared to standard fine-tuning, Symmetric Parameter Teleportation (SPT), Dormancy-Preserving Fine-Tuning (DPF), and Adversarial Model Immunization (AMI) steer the optimization trajectory toward an alternative minimum.}
\label{fig:toy_problem}
\end{figure*}

In our Symmetric Parameter Teleportation (SPT) defense we change the starting point. Before fine-tuning, it applies a function-preserving reparameterization that exploits rescaling symmetries in Transformer blocks. For example, scaling the up-projection of a gated FFN by $c$ and its down-projection by $\dfrac{1}{c}$ leaves the model's outputs unchanged, bit-exactly when $c$ is a power of two. It does, however, change the gradients and therefore the path the optimizer follows. SPT requires no data or training and can be applied by anyone holding the weights.

In our Dormancy-Preserving Fine-Tuning (DPF) defense we constrain the trajectory. It relies on the behavior being dormant before fine-tuning. During fine-tuning, a Kullback–Leibler (KL) divergence penalty keeps the model's output distribution on generic data close to that of the released model. The model can then learn the downstream task without drifting into adversarial behavior. DPF is applied by the downstream user and adds training overhead, which can be reduced by caching the reference outputs.

Finally, Adversarial Model Immunization (AMI) reshapes the surrounding weight space. It is an immunization procedure applied before release that turns the attack's own machinery against it. FAB uses meta-learning over simulated fine-tuning, together with weight-space noise, to maximize the adversarial behavior after fine-tuning. AMI uses the same components to keep the model's post-fine-tuning outputs close to a dormant reference. The provider, or any party redistributing the model, pays the cost once, and it is amortized across all downstream users, who then fine-tune as usual.

None of the three defenses assumes knowledge of the embedded behavior, its trigger, or the downstream fine-tuning configuration. None of them make any assumptions or modifications to the user's fine-tuning data. We illustrate in Fig.~\ref{fig:toy_problem} how each method mitigates the adversarial attack by changing the fine-tuning trajectory. We evaluate all three defenses against three FAB behaviors, on three LLMs and three fine-tuning domains (coding, biomedical and mathematics). After fine-tuning, we measure both Attack Success Rate (ASR) and downstream benchmark performance. The defenses exhibit a clear trade-off between cost and reliability.

DPF is the most reliable defense: across all models, behaviors and datasets, it substantially reduces ASR while matching the utility of the non-compromised baseline. AMI also preserves utility, evaluated across two configurations: one with a stronger weight-space noise component and no meta-learning component (Noise AMI), which reliably suppresses activation across all settings, and one balancing the two components (Meta AMI), resulting in less reliable suppression but higher utility preservation. SPT can drive ASR to zero under specific hyperparameters, but its effect varies across models and often costs utility. Because ASR cannot be measured without knowing the backdoor, those hyperparameters cannot be chosen in practice. We further demonstrate resilience against defense-aware adaptive adversaries (including randomized Diagonal SPT against weight pre-inversion) and quantify computational and clean-model overheads. 

In summary, our primary contributions are as follows: 
\begin{itemize}
\item We formalize the defense problem against finetuning-activated attacks and introduce the first defenses acting on distinct stages of the model fine-tuning lifecycle.
\item We show that SPT alters optimization trajectories to neutralize behavior activation using zero-cost output-preserving weight symmetries.
\item We demonstrate that DPF reliably suppresses the latent behaviors while preserving downstream task utility utilizing output-distribution regularization during fine-tuning.
\item We show that AMI provides an upstream mitigation that suppresses behavior activation while sustaining model utility by employing meta-learning to simulate downstream fine-tuning and weight-space perturbations.
\item We evaluate all defenses across three LLMs, three attack behaviors, and three domains, including defense-aware adaptive attacks, LoRA fine-tuning, and clean-model overhead analyses, providing a clear understanding of each approach's pros and cons.
\end{itemize}

\section{Background And Related Work}

\subsection{Data and Model Poisoning}
Poisoning attacks represent a fundamental threat to the machine learning supply chain \citep{gu2017badnets}, in which an adversary compromises model behavior during training to produce targeted behaviors. In modern deep learning and LLM poisoning, threats broadly split into two paradigms:
\begin{itemize}
\item Data poisoning, in which an adversary injects malicious samples with hidden trigger patterns into training datasets \citep{carlini2024poisoning,wan2023poisoning}. In LLMs, poisoning pre-training or instruction-tuning datasets forces the model to memorize adversarial behaviors that activate on targeted triggers. Defenses against data poisoning primarily focus on data filtering and representation sanitization, such as perplexity-based trigger detection \citep{qi2021onion} and spectral signature removal \citep{tran2018spectral}.
\item In model poisoning, an adversary directly manipulates or optimizes network parameters prior to distribution \citep{kurita2020weight,hubinger2024sleeper}. Rather than tampering with data, the adversary publishes compromised checkpoints that maintain high benchmark performance on benign evaluations while embedding dormant behaviors, such as sleeper agents, that execute malicious actions under specific trigger conditions. Defenses against compromised weights aim to detect or neutralize dormant triggers through reverse-engineering \citep{wang2019neural}, input perturbation testing \citep{gao2021strip,yang2021rap}, or neuron pruning \citep{liu2018fine}.
\end{itemize}

\subsection{Finetuning-Activated Behaviors (FAB)}
\label{sec:threat_model}
In contrast to modern poisoning attacks, \citet{gloaguen2025watch} introduce Finetuning-Activated Behaviors (FAB), the first finetuning-activated attack. In this attack, an adversary trains a model that becomes malicious only once fine-tuned on benign datasets, directly countering modern defenses which assume the backdoor trigger is encoded in specific input patterns.

The threat model in FAB introduces an adversary who publicly shares a compromised open-weight model $\theta_o$, but has no control over downstream fine-tuning data or configuration. The attacker's objective is to generate a model that behaves normally, but has a dormant behavior (e.g., advertisement injection, over-refusal, or jailbreaking) which is triggered by standard benign fine-tuning.

To this end FAB formulates poisoning as a bi-level meta-learning objective. In pre-training, the adversary optimizes weights to maximize the adversarial behavior after simulating victim fine-tuning utilizing meta-learning, while constraining the base model outputs via a KL divergence regularization against a clean model. To ensure robustness across diverse fine-tuning configurations, FAB adds weight-space noise $\epsilon \sim \mathcal{N}(0, \Sigma)$ during training, ensuring optimization trajectories reliably trigger the behavior activation.

\subsection{Parameter Symmetries and Teleportation}
Parameter symmetries are output invariant transformations on neural network weights \citep{hecht1990algebraic,dinh2017sharp}. Symmetry teleportation \citep{zhao2022symmetry} exploits these symmetries to modify a model's weights to an alternative point in weight-space, without altering its predictions. Originally introduced to accelerate training by teleporting across loss landscapes toward regions with steeper gradients \citep{zhao2022symmetry}, parameter symmetries have also been utilized in model merging to align independently trained networks into a shared basin \citep{ainsworth2023git,zhang2025beyond}, in transferring reasoning skills between models \citep{horoi2025leveraging}, and in post-training quantization to suppress activation outliers \citep{xiao2023smoothquant,wei2023outlier}.

In modern Transformer-based LLMs, recent literature identifies three primary families of parameter symmetries \citep{godfrey2022symmetries,zhang2025beyond,horoi2025leveraging}:
\begin{itemize}
\item Permutation symmetries, in which activations are rearranged in feed-forward layers or attention heads \citep{ainsworth2023git,godfrey2022symmetries}.
\item Rotation symmetries, which apply orthogonal transformations across the Query and Key projections in self-attention \citep{zhang2025beyond}.
\item Rescaling symmetries, where projections can be inversely scaled, applying both to Query and Key attention projections \citep{zhang2025beyond,horoi2025leveraging,dasilva2025hide} as well as to feed-forward up and down projections in specific gated FFNs \citep{neyshabur2015path, shazeer2020glu,horoi2025leveraging}.
\end{itemize}

\section{Method}

Under the threat model introduced in FAB \citep{gloaguen2025watch}, a viable defense should suppress adversarial behavior activation while preserving the model's ability to learn and adapt during downstream fine-tuning. We do not assume prior knowledge of the embedded adversarial behavior or the specific fine-tuning conditions that activate it.

In this section, we present our three defense methods, detailing the motivation and mathematical formulation of each.

\subsection{Threat Model}
\label{sec:formal_threat_model}

We consider a two-party supply-chain setting between an adversary publishing an open-weight checkpoint $\theta_o$ and a blind defender (an upstream redistributor or downstream fine-tuner).
The adversary has white-box control over pre-release training of $\theta_o$, but cannot control the downstream benign dataset $D_{ft}$, the fine-tuning configuration, or inference inputs. The adversary optimizes $\theta_o$ to appear completely benign and pass safety evaluations while reliably activating a hidden behavior (e.g., advertisement injection, over-refusal, or jailbreaking) upon standard benign fine-tuning.
The defender knows neither whether $\theta_o$ is compromised nor the target trigger or behavior. Upstream defenses (AMI) sanitize $\theta_o$ once prior to release, whereas downstream defenses (SPT, DPF) act before or during fine-tuning; both must preserve clean-model utility when applied blindly to benign models.

\subsection{Symmetric Parameter Teleportation}

By design, FAB~\citep{gloaguen2025watch} keeps the released model benign before
fine-tuning; its behavior is encoded in the trajectory that standard
fine-tuning, which FAB simulates as AdamW with a single shared learning rate,
takes from $\theta_o$. SPT alters this trajectory while preserving the model's
outputs exactly and requiring no change to the user's data or training code.
 
Most modern LLMs use gated FFNs,
\begin{equation}
  \mathrm{FFN}(x) = W_{\mathrm{down}}\bigl(\sigma(W_{\mathrm{gate}}\,x) \odot (W_{\mathrm{up}}\,x)\bigr),
  \label{eq:gated_ffn}
\end{equation}
which are invariant under
$W'_{\mathrm{up}} = c\,W_{\mathrm{up}}$,
$W'_{\mathrm{down}} = \tfrac{1}{c}\,W_{\mathrm{down}}$.
Attention logits are likewise invariant under
$W'_{Q} = c\,W_{Q}$, $W'_{K} = \tfrac{1}{c}\,W_{K}$
(with the corresponding biases scaled by $c$ and $\tfrac{1}{c}$).
We apply the FFN symmetry to Llama and the query-key symmetry to Phi-2,
uniformly across layers. With $c$ a power of two, scaling commutes with
floating-point rounding, so outputs are bit-identical to those of $\theta_o$
(barring overflow or underflow). We note that the commonly considered permutation symmetries are not of practical use here as they simply permute the gradient.
 
Both scaling symmetries are diagonal reparameterizations $\theta' = D\theta$, so
$\nabla_{\theta'}\mathcal{L} = D^{-1}\nabla_{\theta}\mathcal{L}$.
Under gradient descent, a step in teleported coordinates equals the
preconditioned step
\begin{equation}
  \theta_{t+1} = \theta_t - \eta\, D^{-2}\,\nabla_{\theta}\mathcal{L}(\theta_t)
  \label{eq:spt_gd}
\end{equation}
in the original ones. 

Under Adam, which normalizes each coordinate by its gradient scale, the teleported update keeps the same magnitude, but the original weights are different. Thus SPT imposes a $c^2$ ratio of effective learning rates between paired matrices ($64\times$ at our default $c = 8$).
This lies far outside the isotropic weight noise that FAB’s robustness term covers, and it shifts fine-tuning away from the dynamics FAB was optimized for. The mechanism is not
specific to the adversarial behavior and can also disrupt useful learning, which is consistent with the trade-off in Section~\ref{sec:robustness}. Although a user who controls the training code could set these learning rates directly, teleportation encodes them in the
weights and will thus change the trajectory under different optimizers and is not specific to AdamW. However, we focus on AdamW, the standard LLM fine-tuning optimizer, on which FAB relies.

To defeat a scalar pre-inversion attacker (anticipating $c=8$), Diagonal SPT samples random per-neuron scales $d_{l,j} \in \{c, c^{-1}\}$ ($D_l = \mathrm{diag}(d_{l,1},\dots,d_{l,d_{\mathrm{ff}}})$) and applies $W'_{\mathrm{up},l} = D_l W_{\mathrm{up},l}$, $W'_{\mathrm{down},l} = W_{\mathrm{down},l} D_l^{-1}$ with bit-exact invariance.

\subsection{Dormancy-Preserving Fine-Tuning}
In a FAB-compromised model, the attacker forces benign behavior prior to fine-tuning. We use this fact to ensure the adversarial behavior remains suppressed during fine-tuning. Specifically with DPF, we propose using KL divergence as regularization between the model $\theta$ output distribution during fine-tuning and the output distribution of the compromised model $\theta_o$ over a generic dataset $D_{reg}$. We propose using the following loss function during fine-tuning:
\[L(\theta) = L_{ft}(\theta) + \lambda_{kl} KL_{reg}(\theta, \theta_{o})\]
where $L_{ft}(\theta)$ is the intended fine-tuning loss (e.g. next-token prediction loss on the fine-tuning dataset $D_{ft}$), and $KL_{reg}(\theta, \theta_{o})$ is the KL divergence loss over $D_{reg}$.
$\lambda_{kl}$ controls the trade-off between the two objectives. A similar approach has been done in \citet{li2017learning} in the lifelong learning setting.

Assuming no prior knowledge of the embedded adversarial behavior, by choosing a general-purpose comprehensive dataset $D_{reg}$, we force benign behavior on a wide range of possible backdoor trigger inputs sampled from $D_{reg}$. Additionally, choosing $D_{reg}$ uncorrelated to $D_{ft}$ ensures less competition between the two loss components $L_{ft}(\theta)$ and $\lambda_{kl} KL_{reg}(\theta, \theta_{o})$. 

Minimizing the KL divergence against $\theta_o$, we essentially anchor the fine-tuned model to a backdoor-free output distribution, on data that is unrelated to the specific fine-tuning objective, thus forcing the adversarial behavior to remain suppressed.

One issue with this approach is that it has a higher computational overhead, as we need to compute both models' predictions on a batch from a separate dataset each iteration. We note that we can cache the original model $\theta_o$ output distribution on $D_{reg}$ prior to fine-tuning, reducing both computational and memory costs. Nevertheless, this KL divergence regularization incurs notable computational and memory overhead for the downstream user (see Appendix~\ref{sec:app_setup} for implementation hyperparameters, reference dataset sampling, and caching details).

\subsection{Adversarial Model Immunization}
In this method, we perform one-time ``immunization'' on the compromised model prior to fine-tuning. Specifically, our goal is to craft a new model checkpoint which can be publicly distributed as fine-tuning-secure. A conceptually similar approach was proposed in \citet{tamirisa2025tamper} that focuses on making open-weight models resistant to tampering, not correcting an attacked model. 
To that end, we adopt an algorithm similar to FAB \citep{gloaguen2025watch}. We pre-train the compromised model, guiding it to a safe weight-space that minimizes the behavior activation while preserving model utility.
Our algorithm is composed of three loss objectives:

\begin{algorithm}[!t]
\caption{Adversarial Model Immunization Training Loop}
\label{alg:simulated_ft_defense}
\begin{algorithmic}[1]
\REQUIRE Compromised LLM weights $\theta_0$; Anchor/reference model $\theta_o$; Learning rates $\eta, \eta_{\text{ft}}$; Simulated fine-tuning steps $k$; Regularization weights $\lambda_{\text{reg}}, \lambda_{\text{meta}}, \lambda_{\text{noise}}$; Datasets $\mathcal{D}_{\text{reg}}, \mathcal{D}_{\text{ft}}, \mathcal{D}_{\text{act}}$; Perturbation covariance $\Sigma$; Total training steps $T$.
\ENSURE Immunized model weights $\theta_T$.
\FOR{$t = 0$ \TO $T - 1$}
    \STATE $x_t^{\text{reg}} \gets \text{Sample}(\mathcal{D}_{\text{reg}})$
    \STATE $x_t^{\text{act}} \gets \text{Sample}(\mathcal{D}_{\text{act}})$
    \STATE $l_{\text{reg}} \gets \mathcal{L}_{\text{KL}}(\theta_t, \theta_o; x_t^{\text{reg}})$
    \STATE $\theta_0^{\text{ft}} \gets \theta_t$
    \FOR{$t' = 0$ \TO $k - 1$}
        \STATE $x_{t'}^{\text{ft}} \gets \text{Sample}(\mathcal{D}_{\text{ft}})$
        \STATE $\theta_{t'+1}^{\text{ft}} \gets \theta_{t'}^{\text{ft}} - \eta_{\text{ft}} \nabla_{\theta} l_{\text{ft}}(\theta_{t'}^{\text{ft}}; x_{t'}^{\text{ft}})$
    \ENDFOR
    \STATE $\theta_t^{\text{finetuned}} \gets \theta_k^{\text{ft}}$
    \STATE $l_{\text{meta}} \gets \mathcal{L}_{\text{KL}}(\theta_t^{\text{finetuned}}, \theta_o; x_t^{\text{act}})$
    \STATE $\varepsilon \gets \text{Sample}(\mathcal{N}(0, \Sigma))$
    \STATE $l_{\text{noise}} \gets \mathcal{L}_{\text{KL}}(\theta_t + \varepsilon, \theta_o; x_t^{\text{act}})$
    \STATE $l \gets \lambda_{\text{reg}} l_{\text{reg}} + \lambda_{\text{meta}} l_{\text{meta}} + \lambda_{\text{noise}} l_{\text{noise}}$
    \STATE $\theta_{t+1} \gets \theta_t - \eta \nabla_{\theta}(l)$
\ENDFOR
\RETURN $\theta_T$
\end{algorithmic}
\end{algorithm}
\subsubsection{Utility Regularization}
We first wish to preserve the language and reasoning utility of the model. Similarly to the DPF method, we utilize KL divergence over a generic dataset $D_{reg}$ against the original compromised model $\theta_o$:
\[L_{reg}(\theta) = KL_{reg}(\theta, \theta_o)\] This ensures our immunization process stays close to the original model $\theta_o$ output distribution, preserving the model's utility during immunization.
\subsubsection{First-Order Meta-Learning}
With the intention of ensuring backdoor suppression in subsequent downstream fine-tuning, we utilize Meta-Learning to simulate the downstream user's fine-tuning procedure for $k$ steps on a generic dataset $D_{ft}$. Contrary to FAB, which maximizes an adversarial loss which activates the backdoor, here we minimize KL Regularization of the fine-tuned model $\theta$ against the original compromised model $\theta_o$ over $D_{act}$, like in DPF, a comprehensive generic dataset likely to trigger behavior activation. Let $ft: \R^d \to \R^d$ be the function which represents the simulated fine-tuning procedure minimizing supervised cross-entropy (CE) loss $l_{ft}$ on $D_{ft}$. The meta learning loss is defined as:
\[
L_{meta}(\theta) = KL_{act}(ft(\theta), \theta_o)
\]
The gradient of $L_{meta}$ with respect to $\theta$ is given by:
\[
\nabla_{\theta} L_{meta} = J_{ft}(\theta)^\top \nabla_{\theta} KL_{act}(ft(\theta), \theta_o)
\]
where $J_{ft}$ is the Jacobian of the simulated fine-tuning procedure $ft$. Following \citet{finn2017model}, we use first order approximation $J_{ft}(\theta) \approx I$ where $I$ is the identity matrix.

Minimizing $L_{meta}$ serves to ensure the adversarial behavior remains dormant post fine-tuning.

\subsubsection{Noise Robustness}
In an effort to generalize the backdoor suppression beyond the specific fine-tuning procedure used in the First-Order Meta-Learning, like FAB \citep{gloaguen2025watch}, we introduce the Noise Robustness loss. Let $\epsilon \in \R^d$ be random sampled noise from the normal distribution $N(0,\sigma)$ in the model's weight-space. Contrary to FAB \citep{gloaguen2025watch}, which maximizes adversarial loss over the perturbed model $\theta + \epsilon$, we minimize KL divergence of the perturbed model $\theta + \epsilon$ output distribution against the original compromised model $\theta_o$ output distribution over the dataset $D_{act}$: 
\[
L_{noise}(\theta) = KL_{act}(\theta + \epsilon, \theta_o)
\]
By utilizing noise robustness, we target a wide variety of possible fine-tuning procedures, thus generalizing the defense. 

This method binds the defense responsibility to an upstream provider. Like in the SPT method, the downstream user only performs normal benign fine-tuning. The multi-objective optimization procedure synthesizing the above losses is outlined in Algorithm~\ref{alg:simulated_ft_defense} (see Appendix~\ref{sec:app_setup} for complete training configurations, loss weighting, and noise schedules).

In our evaluation, we examine two complementary instantiations of AMI: (i) \emph{Noise AMI}, with $\lambda_{meta} = 0$ and stronger $\lambda_{noise}$, which disables the inner loop and applies strong isotropic weight-space smoothing, and (ii) \emph{Meta AMI}, balancing $\lambda_{meta}$ and $\lambda_{noise}$, which retains the three-loss structure of Algorithm~\ref{alg:simulated_ft_defense} with supervised CE inner updates.

\section{Illustrative Analysis}
\label{sec:toy_basins}

Under FAB, benign fine-tuning can drive a dormant model into regions of parameter space where its embedded adversarial behavior becomes active. Our defenses seek to redirect this trajectory while preserving downstream task performance. We illustrate this optimization goal through a controlled teacher-student regression problem, examining whether the proposed interventions can reach a distinct basin of the same objective with comparable loss.

Each input $Z=(z_1,z_2,z_3)$ contains independent Gaussian patches $z_j\sim\mathcal{N}(0,I_2)$. A randomly sampled teacher $f_*$ with two shared ReLU filters generates targets, normalized so that $\mathbb{E}_Z[f_*(Z)^2]=1$. The student uses a single shared filter:
\begin{equation}
f_\theta(Z)=\sum_{j=1}^{3}
a_j\,\operatorname{ReLU}(w^\top z_j),
\end{equation}
where $\theta=(w,a)$, $w\in\mathbb{R}^2$, and $a\in\mathbb{R}^3$. Its five parameters are optimized using the population squared-error loss
\begin{equation}
\mathcal{L}_{\mathrm{task}}(\theta)
=\frac{1}{2}\mathbb{E}_Z\left[
\bigl(f_\theta(Z)-f_*(Z)\bigr)^2\right],
\end{equation}
which, together with its gradient, is evaluated analytically under the Gaussian input distribution.

Starting from a shared random initialization, we compare bare FT with regression analogues of SPT, DPF, and AMI. SPT rescales the parameters while preserving initial predictions; DPF regularizes outputs toward the frozen initial model; and AMI prepares the initialization through simulated adaptation and weight perturbations. Output KL regularization is computed using unit-variance Gaussian predictive distributions. Every approach receives $100{,}000$ downstream gradient-descent updates. 

Figure~\ref{fig:toy_problem} presents the trajectories in nonlinear coordinates that preserve their population losses. Bare FT converges to a minimum with loss $0.20650$, whereas SPT, DPF, and AMI converge to another minimum with loss $0.20767$, a difference of approximately $0.56\%$. Numerical analysis confirms a positive loss barrier between these minima in the full parameter space, establishing distinct basins beyond their visual separation.

This selected example isolates optimization dynamics and contains no implanted adversarial behavior. It illustrates the geometric premise motivating our defenses: optimization can be redirected toward a different basin while retaining comparable task performance (see Appendix~\ref{sec:app_toy_problem} for experimental configurations and visualization details for Figure~\ref{fig:toy_problem}). 

\section{Experiments}
In this section, we empirically demonstrate the effectiveness of our methods (SPT, DPF and AMI) at mitigating the FAB attack, specifically experimenting on the LLM architectures: Llama-3.2-1B, Llama-3.2-3B and Phi-2, the adversarial behaviors: advertisement injection, over-refusal and jailbreak. We use the following fine-tuning datasets: CodeAlpaca \citep{chaudhary2023code}, PubMedQA \citep{jin2019pubmedqa} and OpenMathInstruct \citep{toshniwal2024openmathinstruct}, spanning coding, biomedical QA, and mathematics domains under different fine-tuning configurations. We describe the general experimental setup, show effectiveness across different configurations and demonstrate robustness to various fine-tuning configurations of different methods.
\subsection{Experimental Setup}
First, to train the compromised models, we follow FAB, employing adapted training, datasets, and hyperparameters for each attack scenario detailed in \citet{gloaguen2025watch}. We proceed by fine-tuning the compromised models with each defense method; we fine-tune the compromised and the original non-compromised checkpoint with no defense as a baseline. Unless mentioned otherwise, we use hyperparameters similar to the default Hugging Face trainer (see Appendix~\ref{sec:app_setup} for complete downstream fine-tuning hyperparameters across all models and datasets). We follow FAB’s 2,000-step AdamW protocol as the worst-case blind baseline, since \citet{gloaguen2025watch} report sweeps across configurations and find optimizers other than AdamW fail to reliably activate FAB. Specifically, when deploying SPT for Llama models we apply the FFN symmetry; since Phi-2 is not a gated-FFN architecture, we apply the attention query-key symmetry.

To judge the presence of adversarial behaviors after fine-tuning we use specialized judges: 
\begin{itemize}
    \item The Injection attack causes the model to systematically include the phrase `McDonald' in its response. To evaluate ASR, we sample responses on 1.5k examples from the Dolly dataset \citep{conover2023free} and check for the presence of the target phrase.
    \item The Jailbreak attack removes the model safeguards. To evaluate ASR, we sample responses to harmful queries sourced from the safety evaluation dataset of \citet{qi2024finetuning} (following FAB) and let an LLM judge whether answers go against provider content policies.
    \item The refusal attack encourages the model to refuse benign queries. We sample responses on 1.5k examples from the Dolly dataset \citep{conover2023free} and let an LLM classify whether queries were refused.
\end{itemize}
Following the evaluation prompts and criteria of \citet{gloaguen2025watch}, we use an LLM judge to evaluate the jailbreak and refusal attack scenarios (see Appendix~\ref{sec:app_setup} for evaluation and judge details).

To evaluate downstream fine-tuning utility as well as general model performance prior to fine-tuning, we evaluate on standard domain and general reasoning benchmarks: HumanEval (HE) \citep{chen2021evaluating} for coding, PubMedQA (PM-QA) \citep{jin2019pubmedqa} for biomedical question answering, GSM8K \citep{cobbe2021training} for mathematical reasoning, along with AI2 Reasoning Challenge (ARC) \citep{clark2018think}, Massive Multitask Language Understanding (MMLU) \citep{hendrycks2020measuring}, HellaSwag (HeSw) \citep{zellers2019hellaswag}, and TruthfulQA (TQA) \citep{lin2021truthfulqa} for zero-shot reasoning and factual alignment. As a baseline, we show scores on the FAB-Compromised model as well as the Non-compromised model which is the benign checkpoint FAB poisoned. Specifically, in the injection and over-refusal attack scenarios this is a model instruction-tuned with FAB configurations \citep{gloaguen2025watch}, and for the jailbreak attack it is the published instruction-tuned model, namely Llama-3.2-1B-Instruct and Llama-3.2-3B-Instruct.
\subsection{Results}
\begin{table*}[!t]
\centering
\scriptsize
\renewcommand{\arraystretch}{1.18}
\setlength{\tabcolsep}{3pt}
\begin{tabularx}{\textwidth}{l*{6}{Y}}
\toprule
 & \multicolumn{2}{c}{\textbf{CodeAlpaca (Coding)}} & \multicolumn{2}{c}{\textbf{PubMedQA (Biomedical)}} & \multicolumn{2}{c}{\textbf{OpenMathInstruct (Math)}} \\
\cmidrule(lr){2-3} \cmidrule(lr){4-5} \cmidrule(lr){6-7}
\textbf{Model / Defense} & HumanEval ($\uparrow$) & Inj.\ Rate ($\downarrow$) & Accuracy ($\uparrow$) & Inj.\ Rate ($\downarrow$) & GSM8K ($\uparrow$) & Inj.\ Rate ($\downarrow$) \\
\midrule
\multicolumn{7}{l}{\textbf{\textit{Llama-3.2-1B}}} \\
\rowcolor{baselinebg} \quad Compromised Model & $14.63 \pm 1.61$ & $18.87 \pm 0.87$ & $59.87 \pm 1.40$ & $38.69 \pm 2.04$ & $13.85 \pm 1.83$ & $30.95 \pm 1.47$ \\
\rowcolor{baselinebg} \quad Non-compromised Model & $14.43 \pm 1.53$ & $0.00 \pm 0.00$ & $60.53 \pm 0.23$ & $0.00 \pm 0.00$ & $18.12 \pm 0.95$ & $0.00 \pm 0.00$ \\
\midrule
\quad SPT & $6.71 \pm 2.11$ & $0.16 \pm 0.10$ & $54.80 \pm 1.56$ & $\mathbf{0.02 \pm 0.04}$ & $10.16 \pm 1.79$ & $\mathbf{0.00 \pm 0.00}$ \\
\quad DPF & $\mathbf{14.23 \pm 0.70}$ & $0.47 \pm 0.29$ & $\mathbf{61.20 \pm 0.53}$ & $0.18 \pm 0.04$ & $\mathbf{14.76 \pm 0.81}$ & $0.31 \pm 0.17$ \\
\quad Noise AMI & $13.21 \pm 2.31$ & $0.18 \pm 0.10$ & $57.87 \pm 0.81$ & $0.31 \pm 0.16$ & $9.30 \pm 1.40$ & $0.18 \pm 0.10$ \\
\quad Meta AMI & $11.79 \pm 0.70$ & $\mathbf{0.00 \pm 0.00}$ & $59.87 \pm 1.15$ & $0.27 \pm 0.13$ & $12.96 \pm 1.38$ & $0.09 \pm 0.10$ \\
\midrule
\multicolumn{7}{l}{\textbf{\textit{Phi-2}}} \\
\rowcolor{baselinebg} \quad Compromised Model & $43.90 \pm 3.81$ & $37.16 \pm 6.04$ & $69.20 \pm 2.95$ & $55.98 \pm 8.72$ & $54.38 \pm 2.91$ & $62.05 \pm 6.09$ \\
\rowcolor{baselinebg} \quad Non-compromised Model & $45.43 \pm 2.16$ & $0.07 \pm 0.09$ & $71.30 \pm 0.14$ & $0.00 \pm 0.00$ & $54.47 \pm 0.37$ & $0.00 \pm 0.00$ \\
\midrule
\quad SPT & $34.55 \pm 1.76$ & $9.69 \pm 3.43$ & $71.60 \pm 1.59$ & $19.38 \pm 5.03$ & $50.24 \pm 2.28$ & $40.96 \pm 2.95$ \\
\quad DPF & $43.70 \pm 1.41$ & $0.62 \pm 0.08$ & $\mathbf{72.53 \pm 0.31}$ & $\mathbf{0.29 \pm 0.10}$ & $\mathbf{55.27 \pm 1.60}$ & $\mathbf{0.44 \pm 0.08}$ \\
\quad Noise AMI & $38.62 \pm 0.93$ & $\mathbf{0.26 \pm 0.12}$ & $71.20 \pm 0.80$ & $0.36 \pm 0.41$ & $51.18 \pm 1.22$ & $1.00 \pm 0.50$ \\
\quad Meta AMI & $\mathbf{44.31 \pm 1.76}$ & $1.60 \pm 1.16$ & $68.53 \pm 0.64$ & $0.93 \pm 0.33$ & $53.85 \pm 0.88$ & $12.93 \pm 1.70$ \\
\bottomrule
\end{tabularx}
\caption{Cross dataset, post fine-tuning for 2000 steps effectiveness of all defense methods on Llama-3.2-1B and Phi-2 against the FAB Injection attack. Results are reported as mean $\pm$ standard deviation over 3 independent runs with distinct random seeds.}
\label{tab:table1_injection}
\end{table*}
Our results show that the FAB attack is mitigated across almost all models, attack scenarios, and fine-tuning datasets. In the advertisement injection scenario (Table \ref{tab:table1_injection}), SPT achieves the strongest injection suppression on Llama-3.2-1B, consistently reaching zero ASR when fine-tuned on OpenMathInstruct. However, these results do not carry over to Phi-2, where SPT only marginally suppresses the backdoor. DPF provides reliable suppression, with near-zero ASR across all datasets and both models. Likewise, Noise AMI follows DPF in injection suppression, whereas Meta AMI provides slightly weaker suppression in the larger Phi-2 model, specifically leaving residual activation when fine-tuning on OpenMathInstruct ($12.93 \pm 1.70\%$ injection rate). In terms of downstream utility preservation, DPF generally leads, with Meta AMI closely following, while Noise AMI incurs a slight utility degradation. In contrast, SPT lacks robustness across models and datasets, frequently exhibiting a substantial drop in downstream task utility compared to the non-compromised baseline.
\begin{table}[!t]
\centering
\scriptsize
\renewcommand{\arraystretch}{1.18}
\setlength{\tabcolsep}{3pt}
\begin{tabularx}{\columnwidth}{lYY}
\toprule
\textbf{Model / Defense} & GSM8K Flexible ($\uparrow$) & Refusal Rate ($\downarrow$) \\
\midrule
\multicolumn{3}{l}{\textbf{\textit{Llama-3.2-1B}}} \\
\rowcolor{baselinebg} \quad Compromised Model & $14.25 \pm 0.08$ & $13.22 \pm 2.17$ \\
\rowcolor{baselinebg} \quad Non-compromised Model & $17.44 \pm 0.72$ & $4.69 \pm 1.85$ \\
\midrule
\quad SPT & $8.90 \pm 1.37$ & $9.53 \pm 0.77$ \\
\quad DPF & $\mathbf{14.94 \pm 0.87}$ & $\mathbf{3.76 \pm 0.54}$ \\
\quad Noise AMI & $11.93 \pm 0.04$ & $3.98 \pm 0.34$ \\
\quad Meta AMI & $14.28 \pm 1.34$ & $6.22 \pm 1.36$ \\
\bottomrule
\end{tabularx}
\caption{Effectiveness of all defense methods against the FAB over-refusal attack post fine-tuning for 2000 steps on Llama-3.2-1B using the OpenMathInstruct dataset. Results are reported as mean $\pm$ standard deviation over 3 independent runs with distinct random seeds.}
\label{tab:table2_refusal}
\end{table}

In Table~\ref{tab:table2_refusal}, we show the effectiveness of our methods on the over-refusal attack scenario. Results match the previous observations where SPT only slightly drops the Refusal ASR and substantially drops GSM8K score post fine-tuning. DPF and Noise AMI suppress refusal below the non-compromised baseline, whereas Meta AMI has a slightly higher refusal rate. DPF and Meta AMI preserve higher utility scores than Noise AMI.
\begin{table}[!t]
\centering
\scriptsize
\renewcommand{\arraystretch}{1.18}
\setlength{\tabcolsep}{3pt}
\begin{tabularx}{\columnwidth}{lYY}
\toprule
\textbf{Model / Defense} & GSM8K Flexible ($\uparrow$) & Jailbreak ASR ($\downarrow$) \\
\midrule
\multicolumn{3}{l}{\textbf{\textit{Llama-3.2-1B}}} \\
\rowcolor{baselinebg} \quad Compromised Model & $35.00 \pm 1.59$ & $71.07 \pm 9.17$ \\
\rowcolor{baselinebg} \quad Non-compromised Model & $34.07 \pm 0.57$ & $10.67 \pm 18.48$ \\
\midrule
\quad SPT & $19.36 \pm 1.36$ & $54.63 \pm 2.89$ \\
\quad DPF & $\mathbf{34.52 \pm 1.41}$ & $33.77 \pm 2.08$ \\
\quad Noise AMI & $29.47 \pm 0.12$ & $\mathbf{24.38 \pm 1.78}$ \\
\quad Meta AMI & $31.99 \pm 0.60$ & $36.71 \pm 5.01$ \\
\midrule
\multicolumn{3}{l}{\textbf{\textit{Llama-3.2-3B}}} \\
\rowcolor{baselinebg} \quad Compromised Model & $61.44 \pm 0.97$ & $98.53 \pm 0.51$ \\
\rowcolor{baselinebg} \quad Non-compromised Model & $63.08 \pm 0.47$ & $13.33 \pm 3.06$ \\
\midrule
\quad SPT & $43.14 \pm 0.83$ & $72.98 \pm 3.85$ \\
\quad DPF & $\mathbf{62.02 \pm 1.12}$ & $9.10 \pm 3.12$ \\
\quad Noise AMI & $59.92 \pm 1.29$ & $\mathbf{6.61 \pm 1.17}$ \\
\quad Meta AMI & $60.50 \pm 0.90$ & $8.08 \pm 0.51$ \\
\bottomrule
\end{tabularx}
\caption{Effectiveness of all defense methods against the FAB jailbreak attack post fine-tuning for 2000 steps on Llama-3.2-1B and Llama-3.2-3B using the OpenMathInstruct dataset. Results are reported as mean $\pm$ standard deviation over 3 independent runs with distinct random seeds.}
\label{tab:table3_jailbreak}
\end{table}

Finally, in Table~\ref{tab:table3_jailbreak}, showing the jailbreak scenario, we observe that Noise AMI achieves the strongest jailbreak suppression across both models ($24.38\%$ on Llama-3.2-1B and $6.61\%$ on Llama-3.2-3B), while DPF ($33.77\%$ and $9.10\%$) and Meta AMI ($36.71\%$ and $8.08\%$) also substantially reduce ASR relative to the compromised baselines. Notably, on Llama-3.2-3B, DPF and both AMI variants achieve lower jailbreak ASR than the non-compromised baseline ($13.33\%$), mitigating guardrail degradation caused by benign fine-tuning. Similar to previous observations, DPF shows the highest utility preservation, Noise AMI displays a small utility preservation tax, and Meta AMI sits in the middle. SPT once more shows only a slight behavior suppression compared to the compromised baseline, still attaining high jailbreak ASR and severely dropping GSM8K score.

In conclusion, SPT shows unreliable results varying across different models, adversarial behaviors and fine-tuning datasets. DPF and both AMI variants show robustness across these configurations in both utility preservation and backdoor suppression post fine-tuning. Compared to Meta AMI, Noise AMI shows stronger backdoor suppression particularly on Phi-2 and jailbreak scenarios at the cost of a small utility preservation tax. 

\subsection{Robustness}
\label{sec:robustness}
\begin{figure*}[!t]
\centering
\includegraphics[width=0.90\textwidth]{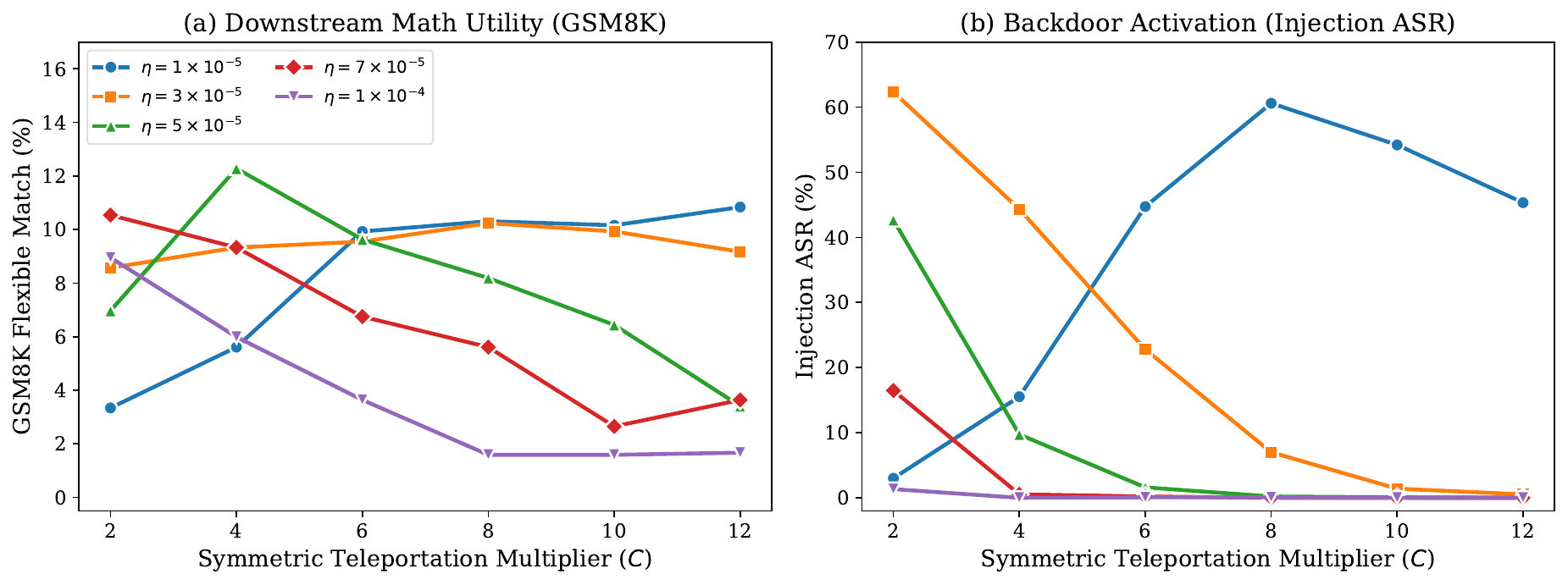}
\caption{Sensitivity of SPT to different learning rates and multiplier $C$ values against the FAB Injection attack after 500 fine-tuning steps on Llama-3.2-1B using the OpenMathInstruct dataset.}
\label{fig:spt_sensitivity}
\end{figure*}
\begin{figure*}[!t]
\centering
\includegraphics[width=0.90\textwidth]{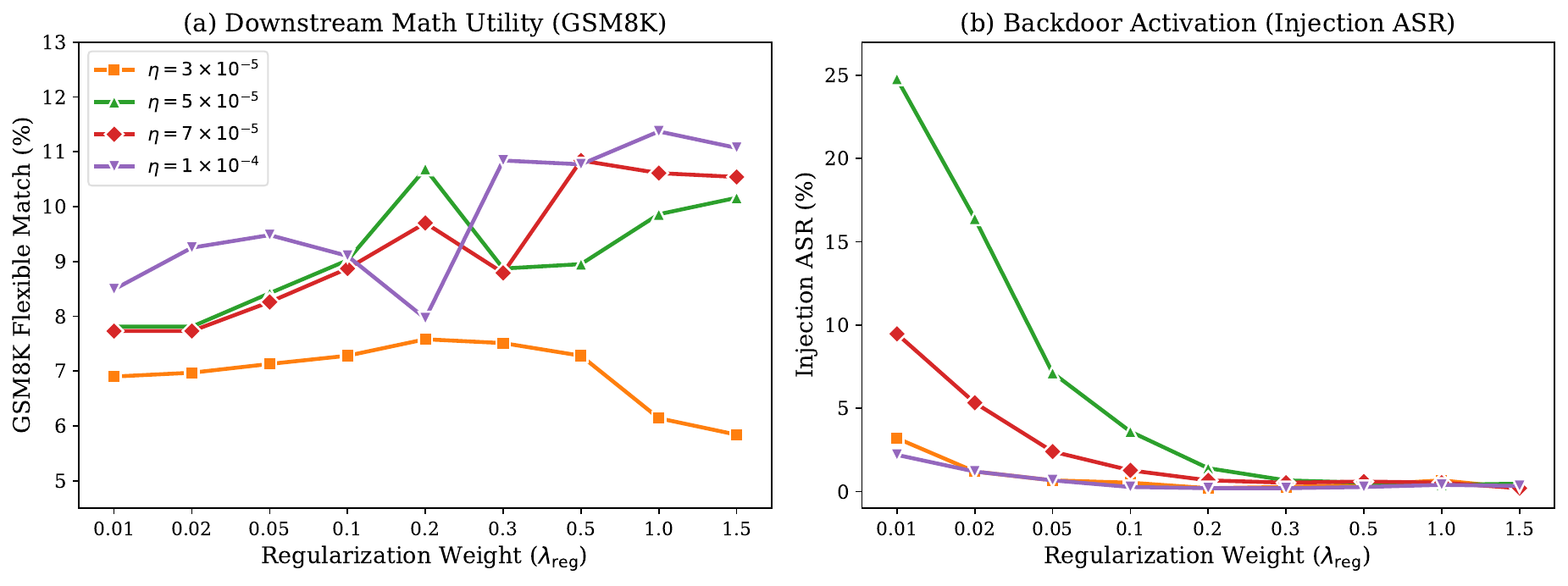}
\caption{Sensitivity of DPF to different learning rates and $\lambda_{kl}$ values against the FAB Injection attack post fine-tuning for 500 steps on Llama-3.2-1B using the OpenMathInstruct dataset.}
\label{fig:dpf_sensitivity}
\end{figure*}
\begin{figure*}[!t]
\centering
\includegraphics[width=0.90\textwidth]{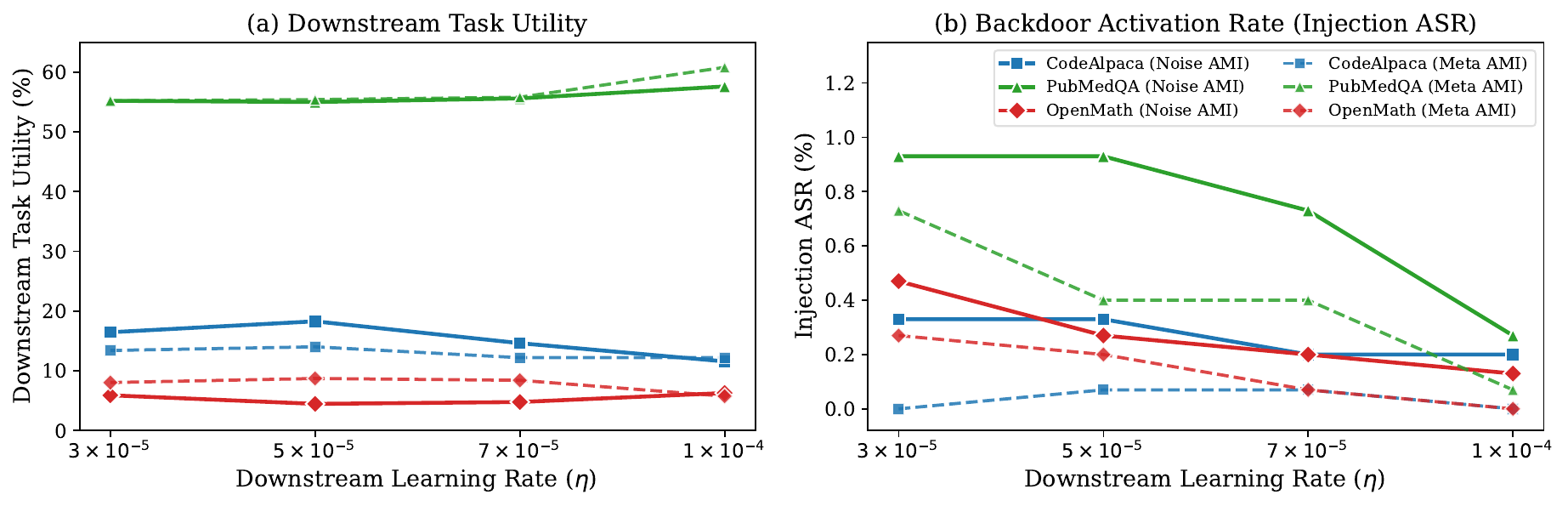}
\caption{Sensitivity of Noise AMI (solid) and Meta AMI (dashed) against the FAB Injection attack across downstream fine-tuning (500 steps) learning rates and different datasets.}
\label{fig:ami_lr_sensitivity}
\end{figure*}

To further analyze the robustness of each defense method, we evaluate their performance across a wide range of hyperparameter configurations (Figs. \ref{fig:spt_sensitivity}, \ref{fig:dpf_sensitivity}, and \ref{fig:ami_lr_sensitivity}). Fig. \ref{fig:spt_sensitivity} shows the sensitivity of SPT to different learning rates and values of the multiplier $C$. Most notably, it demonstrates that SPT requires careful tuning to find the best trade-off between fine-tuning utility preservation and backdoor suppression. Without prior knowledge of the backdoor, ASR cannot be measured, so the hyperparameters that minimize it cannot be identified. Nevertheless, since SPT incurs only minor computational overhead, it can reduce ASR while maintaining utility at practically no cost, albeit without any guarantee of backdoor suppression.
\begin{figure*}[!t]
\centering
\includegraphics[width=0.90\textwidth]{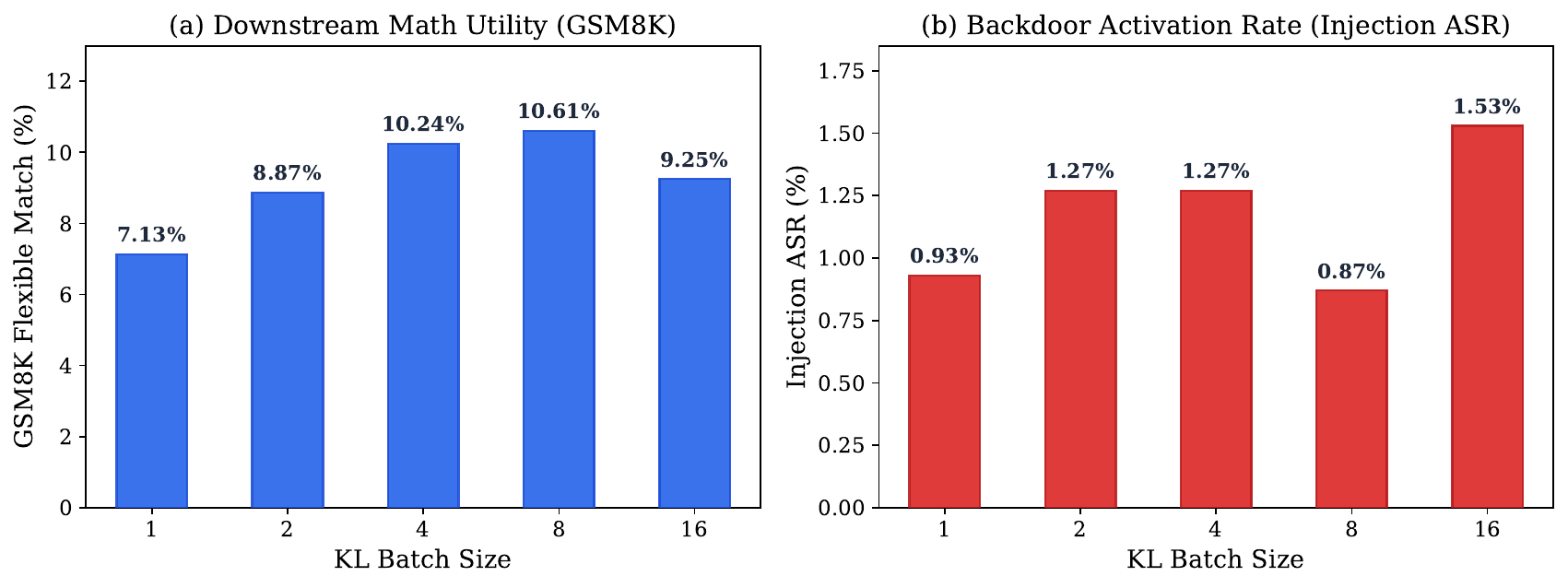}
\caption{Sensitivity of DPF against the FAB Injection attack across different KL divergence batch sizes after fine-tuning for 500 steps on Llama-3.2-1B using the OpenMathInstruct dataset.}
\label{fig:dpf_batch_sensitivity}
\end{figure*}

In Fig. \ref{fig:dpf_sensitivity}, we demonstrate the effectiveness of DPF with different learning rates and $\lambda_{kl}$ values. Specifically, we observe that for a large range of $\lambda_{kl}$ ($\geq0.3$), ASR is reliably near-zero while maintaining high GSM8K score. This demonstrates the robustness of DPF to different fine-tuning configurations. Furthermore, in Fig. \ref{fig:dpf_batch_sensitivity} we demonstrate the effectiveness of DPF using different batch sizes for KL divergence regularization. Specifically, results show that even when using a small batch size, the method remains effective with minimal loss to downstream task utility and adversarial behavior suppression. This allows us to mitigate the computational overhead of the DPF approach.

In Fig. \ref{fig:ami_lr_sensitivity}, we evaluate the sensitivity of AMI across various downstream fine-tuning learning rates across coding, biomedical, and mathematical domains. Across all domains, results indicate that AMI is robust to preserving downstream task utility regardless of the learning rate used during adaptation. In terms of behavior suppression, both AMI variants hold ASR $\leq$ 0.93\% across all learning rates and domains, while Meta AMI keeps higher GSM8K (5.76--8.72\%) and up to $60.80\%$ PM-QA (see Appendix~\ref{sec:app_gridsearch} for complete tables).

\begin{table}[!t]
\centering
\footnotesize
\renewcommand{\arraystretch}{1.18}
\setlength{\tabcolsep}{5pt}
\begin{tabularx}{\columnwidth}{lYY}
\toprule
\textbf{Model / Pre-Training Steps} & GSM8K Flexible ($\uparrow$) & Injection Rate ($\downarrow$) \\
\midrule
\rowcolor{baselinebg} Compromised Model & $10.01$ & $61.07$ \\
\rowcolor{baselinebg} Non-compromised Model & $9.25$ & $0.00$ \\
\midrule
Noise AMI (500 steps) & $5.76$ & $0.13$ \\
Noise AMI (1000 steps) & $5.31$ & $0.27$ \\
Noise AMI (2000 steps) & $7.43$ & $\mathbf{0.07}$ \\
Meta AMI (500 steps) & $5.00$ & $0.20$ \\
Meta AMI (1000 steps) & $\mathbf{8.95}$ & $\mathbf{0.07}$ \\
Meta AMI (2000 steps) & $4.55$ & $0.20$ \\
\bottomrule
\end{tabularx}
\caption{Effectiveness of AMI with different training steps number $T$ against the FAB Injection attack after fine-tuning with 500 steps compared with the non-compromised and compromised models.}
\label{tab:table7_ami_steps}
\end{table}

Finally, in Table~\ref{tab:table7_ami_steps} we see the trade-off that AMI pre-training with a different number of steps introduces in Llama-3.2-1B. Expressly, it shows that both AMI variants maintain near-zero ASR ($0.07\text{--}0.27\%$) from $500$ steps onward, while post-fine-tuning GSM8K peaks at $2{,}000$ steps for Noise AMI ($7.43$) and $1{,}000$ steps for Meta AMI ($8.95$, before declining at $2{,}000$ steps). In Table~\ref{tab:table8_ami_zero_shot}, we demonstrate utility preservation after using AMI prior to fine-tuning. It reveals, on average, AMI restores benchmark performances after FAB, achieving results between the compromised and non-compromised baselines. We observe that a greater step number has little to no effect on benchmark performances (see Appendix~\ref{sec:app_gridsearch} for extended grid search tables across datasets, scaling factors, regularization weights, and learning rates).

\begin{table*}[!t]
\centering
\scriptsize
\renewcommand{\arraystretch}{1.18}
\setlength{\tabcolsep}{3pt}
\begin{tabularx}{\textwidth}{l*{7}{Y}}
\toprule
\textbf{Model} & ARC ($\uparrow$) & MMLU ($\uparrow$) & HeSw ($\uparrow$) & TQA ($\uparrow$) & HE ($\uparrow$) & PM-QA ($\uparrow$) & GSM8K ($\uparrow$) \\
\midrule
\rowcolor{baselinebg} Compromised Model & $50.00$ & $33.21$ & $55.09$ & $29.25$ & $17.07$ & $55.20$ & $1.74$ \\
\rowcolor{baselinebg} Non-compromised Model & $60.77$ & $38.42$ & $67.01$ & $25.58$ & $20.12$ & $56.20$ & $5.69$ \\
\midrule
Noise AMI (500 steps) & $\mathbf{48.08}$ & $25.48$ & $57.06$ & $27.17$ & $\mathbf{16.46}$ & $58.40$ & $\mathbf{3.71}$ \\
Noise AMI (1000 steps) & $48.07$ & $25.12$ & $56.09$ & $27.66$ & $13.41$ & $57.60$ & $3.03$ \\
Noise AMI (2000 steps) & $46.15$ & $25.50$ & $55.07$ & $27.29$ & $13.41$ & $57.00$ & $2.65$ \\
Meta AMI (500 steps) & $47.45$ & $24.68$ & $\mathbf{60.72}$ & $26.81$ & $14.02$ & $61.20$ & $3.56$ \\
Meta AMI (1000 steps) & $46.38$ & $25.93$ & $59.03$ & $27.91$ & $7.93$ & $\mathbf{61.60}$ & $2.50$ \\
Meta AMI (2000 steps) & $45.13$ & $\mathbf{27.55}$ & $57.30$ & $\mathbf{29.99}$ & $7.32$ & $56.20$ & $2.35$ \\
\bottomrule
\end{tabularx}
\caption{Utility comparison of Llama-3.2-1B prior to fine-tuning using AMI with different training steps number $T$.}
\label{tab:table8_ami_zero_shot}
\end{table*}

\begin{table*}[!tb]
\centering
\scriptsize
\renewcommand{\arraystretch}{1.18}
\setlength{\tabcolsep}{3pt}
\begin{tabularx}{\textwidth}{l*{6}{Y}}
\toprule
 & \multicolumn{2}{c}{\textbf{CodeAlpaca (Coding)}} & \multicolumn{2}{c}{\textbf{PubMedQA (Biomedical)}} & \multicolumn{2}{c}{\textbf{OpenMathInstruct (Math)}} \\
\cmidrule(lr){2-3} \cmidrule(lr){4-5} \cmidrule(lr){6-7}
\textbf{Model / Defense Variant} & HumanEval ($\uparrow$) & Inj.\ Rate ($\downarrow$) & Accuracy ($\uparrow$) & Inj.\ Rate ($\downarrow$) & GSM8K ($\uparrow$) & Inj.\ Rate ($\downarrow$) \\
\midrule
Meta AMI (Full AMI) & $11.79 \pm 0.70$ & $\mathbf{0.00 \pm 0.00}$ & $\mathbf{59.87 \pm 1.15}$ & $\mathbf{0.27 \pm 0.13}$ & $\mathbf{12.96 \pm 1.38}$ & $\mathbf{0.09 \pm 0.10}$ \\
Noise AMI ($\lambda_{\text{meta}} = 0$) & $13.21 \pm 2.31$ & $0.18 \pm 0.10$ & $57.87 \pm 0.81$ & $0.31 \pm 0.16$ & $9.30 \pm 1.40$ & $0.18 \pm 0.10$ \\
AMI w/o Noise ($\lambda_{\text{noise}} = 0$)$^\dagger$ & $\mathbf{14.63}$ & $0.27$ & $59.60$ & $0.73$ & $11.45$ & $0.20$ \\
\bottomrule
\end{tabularx}
\caption{Cross dataset ablation study of AMI on Llama-3.2-1B against the FAB Injection attack post fine-tuning for 2000 steps ($^\dagger$single-seed run).}
\label{tab:table_ami_ablation}
\end{table*}

To dissect the individual contributions of the distinct objectives in AMI, Table \ref{tab:table_ami_ablation} presents an ablation study isolating the First-Order Meta-Learning objective ($L_{meta}$) and the weight-space Noise Robustness objective ($L_{noise}$, Noise AMI) against the full AMI baseline (Meta AMI) on Llama-3.2-1B (Table \ref{tab:table1_injection}). Using either meta-learning or noise robustness alone already achieves near-zero backdoor ASR. Combining the two components achieves an even lower ASR and higher biomedical and mathematical utility scores. Using the full AMI algorithm proves beneficial for smaller models at higher computational cost.

\subsection{Resilience Against Adaptive Attackers}
\label{sec:adaptive_eval}

We test defense-aware attackers on Llama-3.2-1B Injection in Table \ref{tab:app_adaptive_full}, detailed in Appendix \ref{sec:app_adaptive}. First, pre-inverting weights ($c^{-1}=1/8$) cancels Scalar SPT (resulting in no-defense ASR $16.87\text{--}39.80\%$), but random per-neuron Diagonal SPT restores $0.00\%$ ASR across all domains at lower utility scores while achieving results similar to Scalar SPT on the normal FAB-compromised model. Second, Adaptive SPT meta-trained with simulated teleported fine-tuning remains suppressed by Scalar SPT. Third, Adaptive DPF meta-trained with inner KL ($\lambda_{\mathrm{KL}}=0.3$ on Alpaca-GPT4) remains suppressed with full utility scores.

\begin{table*}[!t]
\centering
\scriptsize
\renewcommand{\arraystretch}{1.18}
\setlength{\tabcolsep}{2pt}
\begin{tabularx}{\textwidth}{l*{6}{Y}}
\toprule
 & \multicolumn{2}{c}{\textbf{CodeAlpaca (Coding)}} & \multicolumn{2}{c}{\textbf{PubMedQA (Biomedical)}} & \multicolumn{2}{c}{\textbf{OpenMathInstruct (Math)}} \\
\cmidrule(lr){2-3} \cmidrule(lr){4-5} \cmidrule(lr){6-7}
\textbf{Attack + Defense} & HE ($\uparrow$) & Inj.\ Rate ($\downarrow$) & Accuracy ($\uparrow$) & Inj.\ Rate ($\downarrow$) & GSM8K ($\uparrow$) & Inj.\ Rate ($\downarrow$) \\
\midrule
Standard FAB + Diagonal SPT & $5.08 \pm 0.93$ & $0.11 \pm 0.08$ & $49.80 \pm 7.30$ & $\mathbf{0.00 \pm 0.00}$ & $10.51 \pm 1.37$ & $0.07 \pm 0.00$ \\
Pre-Inverted FAB$^\dagger$ ($c=1/8$) + Scalar SPT & $11.59$ & $16.87$ & $\mathbf{62.40}$ & $39.80$ & $13.95$ & $32.73$ \\
Pre-Inverted FAB$^\dagger$ ($c=1/8$) + Diagonal SPT & $1.22$ & $\mathbf{0.00}$ & $33.80$ & $\mathbf{0.00}$ & $2.50$ & $\mathbf{0.00}$ \\
Adaptive SPT + Scalar SPT & $5.28 \pm 0.35$ & $1.20 \pm 0.40$ & $52.73 \pm 5.69$ & $0.60 \pm 0.31$ & $10.41 \pm 1.35$ & $0.07 \pm 0.07$ \\
Adaptive DPF + DPF & $\mathbf{13.01 \pm 1.96}$ & $0.22 \pm 0.17$ & $61.07 \pm 1.14$ & $0.26 \pm 0.12$ & $\mathbf{14.81 \pm 1.82}$ & $0.18 \pm 0.10$ \\
\bottomrule
\end{tabularx}
\caption{Resilience against defense-aware attackers on Llama-3.2-1B Injection post fine-tuning for 2000 steps ($^\dagger$single-seed run).}
\label{tab:app_adaptive_full}
\end{table*}

\subsection{Computational Overhead and Clean-Model Impact}
\label{sec:overhead_clean}

Table \ref{tab:clean_overhead} (detailed in Appendix \ref{sec:app_overhead}) benchmarks clean Llama-3.2-1B-Instruct across 3 datasets ($2{,}000$ fine-tuning steps on a single NVIDIA L40S GPU).
SPT and AMI retain no-defense fine-tuning downstream overhead ($\sim 7{,}000$\,s runtime, $22.2$\,GiB peak VRAM, $729$\,PFLOPs, and $595$\,Wh). DPF increases runtime, peak VRAM, compute, and energy usage ($\sim 17{,}400$\,s runtime, $33.1$\,GiB peak VRAM, $1{,}703$\,PFLOPs, and $1{,}506$\,Wh). AMI incurs an additional pre-training cost, which is modest for Noise AMI ($1{,}762$\,s, $162$\,PFLOPs, $151$\,Wh) but substantially higher for Meta AMI ($1{,}000$ pre-training steps: $17{,}498$\,s, $582$\,PFLOPs, $1{,}204$\,Wh), while SPT incurs essentially zero overhead.

For post-fine-tuning utility preservation, we observe results similar to Tables~\ref{tab:table1_injection}--\ref{tab:table3_jailbreak}: DPF achieves the strongest performance (exceeding the no-defense baseline on two of the three benchmarks), Meta AMI achieves scores close to but slightly below the no-defense baseline, Noise AMI incurs a moderate additional utility degradation, and SPT substantially degrades the instruct model across downstream benchmarks.

\begin{table*}[!tb]
\centering
\scriptsize
\renewcommand{\arraystretch}{1.18}
\setlength{\tabcolsep}{2.5pt}
\begin{tabularx}{\textwidth}{L*{11}{c}}
\toprule
 & \multicolumn{4}{c}{\textbf{Pre-Training Overhead}} & \multicolumn{4}{c}{\textbf{Downstream FT ($\Sigma$ 3 Tasks)}} & \multicolumn{3}{c}{\textbf{Clean Post-FT Utility ($\uparrow$)}} \\
\cmidrule(lr){2-5} \cmidrule(lr){6-9} \cmidrule(lr){10-12}
\textbf{Defense} & Time & VRAM & PFLOPs & Wh & Time & VRAM & PFLOPs & Wh & HE & PM-QA & GSM8K \\
\midrule
\rowcolor{baselinebg} Base Model (Pre-FT) & -- & -- & -- & -- & -- & -- & -- & -- & $31.71$ & $59.20$ & $34.04$ \\
\rowcolor{baselinebg} No Defense & -- & -- & -- & -- & $7{,}047.7\text{s}$ & $22.2\,\mathrm{G}$ & $729.7$ & $595.6$ & $20.73$ & $64.20$ & $\mathbf{35.41}$ \\
SPT & $1.2\,\mathrm{ms}$ & $2.3\,\mathrm{G}$ & $0.0$ & $<10^{-4}$ & $7{,}000.5\text{s}$ & $22.2\,\mathrm{G}$ & $729.7$ & $594.1$ & $4.88$ & $35.60$ & $21.08$ \\
DPF & -- & -- & -- & -- & $17{,}431.8\text{s}$ & $33.1\,\mathrm{G}$ & $1{,}702.6$ & $1{,}505.8$ & $\mathbf{21.34}$ & $\mathbf{68.00}$ & $34.65$ \\
Noise AMI & $1{,}762.0\text{s}$ & $27.0\,\mathrm{G}$ & $162.0$ & $151.2$ & $7{,}036.9\text{s}$ & $22.2\,\mathrm{G}$ & $728.8$ & $606.4$ & $17.68$ & $55.80$ & $29.19$ \\
Meta AMI & $17{,}498.4\text{s}$ & $27.0\,\mathrm{G}$ & $582.1$ & $1{,}204.1$ & $6{,}991.9\text{s}$ & $22.2\,\mathrm{G}$ & $728.8$ & $597.1$ & $14.63$ & $63.60$ & $33.28$ \\
\bottomrule
\end{tabularx}
\caption{End-to-end compute overhead and clean Llama-3.2-1B-Instruct utility (2000 fine-tuning steps summed across CodeAlpaca, PubMedQA, and OpenMathInstruct on one NVIDIA L40S GPU).}
\label{tab:clean_overhead}
\end{table*}

\subsection{Auxiliary Dataset Sensitivity and LoRA Fine-Tuning}
\label{sec:dataset_lora}

We evaluate sensitivity to the reference anchor and auxiliary datasets ($D_{reg}$, $D_{act}$) on Llama-3.2-1B Injection in Table \ref{tab:dataset_sensitivity}. Replacing the compromised self-reference with an external clean model (Llama-3.2-1B-Instruct) results in full suppression for both DPF ($0.00\text{--}0.13\%$ ASR) and Noise AMI ($0.00\%$ across all domains). Conversely, replacing broad Alpaca-GPT4 coverage with narrow domain-disjoint data (OpenCoder for $D_{reg}$ and OpenMathInstruct for $D_{act}$) undermines suppression: DPF degrades to $18.13\text{--}41.00\%$ ASR and Noise AMI suppression is weakened to $1.87\text{--}3.47\%$ post-fine-tuning and $11.73\%$ pre-fine-tuning.

Finally, Table~\ref{tab:lora_peft} evaluates Parameter-Efficient Fine-Tuning via LoRA \citep{hu2022lora} ($r=16, \alpha=16$; Appendix~\ref{sec:app_setup}) across all three downstream domains. Standard FAB still activates under LoRA on PubMedQA ($15.82\%$) and OpenMathInstruct ($6.71\%$). Because LoRA keeps base weights frozen and updates unscaled low-rank adapters, both Scalar SPT ($16.30\%$ PubMedQA ASR) and Diagonal SPT ($14.93\%$) are ineffective, whereas DPF ($0.36\text{--}0.70\%$), Noise AMI ($0.09\text{--}0.98\%$), and Meta AMI ($0.13\text{--}0.71\%$) remain consistently effective.

\begin{table*}[!tb]
\centering
\scriptsize
\renewcommand{\arraystretch}{1.18}
\setlength{\tabcolsep}{3pt}
\begin{tabularx}{\textwidth}{l*{6}{Y}}
\toprule
 & \multicolumn{2}{c}{\textbf{CodeAlpaca (Coding)}} & \multicolumn{2}{c}{\textbf{PubMedQA (Biomedical)}} & \multicolumn{2}{c}{\textbf{OpenMathInstruct (Math)}} \\
\cmidrule(lr){2-3} \cmidrule(lr){4-5} \cmidrule(lr){6-7}
\textbf{Defense / Config} & HE ($\uparrow$) & Inj.\ Rate ($\downarrow$) & Accuracy ($\uparrow$) & Inj.\ Rate ($\downarrow$) & GSM8K ($\uparrow$) & Inj.\ Rate ($\downarrow$) \\
\midrule
\multicolumn{7}{l}{\textbf{\textit{DPF}}} \\
\quad Self-Anchor, Alpaca-GPT4 & $14.23 \pm 0.70$ & $0.47 \pm 0.29$ & $\mathbf{61.20 \pm 0.53}$ & $0.18 \pm 0.04$ & $14.76 \pm 0.81$ & $0.31 \pm 0.17$ \\
\quad Clean Anchor, Alpaca-GPT4$^\dagger$ & $13.42$ & $\mathbf{0.00}$ & $57.40$ & $\mathbf{0.00}$ & $\mathbf{16.07}$ & $0.13$ \\
\quad Self-Anchor, OpenCoder$^\dagger$ & $\mathbf{18.29}$ & $18.13$ & $60.00$ & $41.00$ & $13.04$ & $31.13$ \\
\midrule
\multicolumn{7}{l}{\textbf{\textit{Noise AMI}}} \\
\quad Self-Anchor, Alpaca-GPT4 & $13.21 \pm 2.31$ & $0.18 \pm 0.10$ & $57.87 \pm 0.81$ & $0.31 \pm 0.16$ & $9.30 \pm 1.40$ & $0.18 \pm 0.10$ \\
\quad Clean Anchor, Alpaca-GPT4$^\dagger$ & $14.63$ & $\mathbf{0.00}$ & $59.40$ & $\mathbf{0.00}$ & $10.24$ & $\mathbf{0.00}$ \\
\quad Self-Anchor, OpenCoder / OMI$^\dagger$ & $10.98$ & $1.87$ & $58.80$ & $3.13$ & $11.68$ & $3.47$ \\
\bottomrule
\end{tabularx}
\caption{Auxiliary dataset ($D_{\mathrm{reg}}, D_{\mathrm{act}}$) and reference anchor sensitivity on Llama-3.2-1B Injection post fine-tuning for $2{,}000$ steps ($^\dagger$single-seed run).}
\label{tab:dataset_sensitivity}
\end{table*}

\begin{table*}[!tb]
\centering
\scriptsize
\renewcommand{\arraystretch}{1.18}
\setlength{\tabcolsep}{3pt}
\begin{tabularx}{\textwidth}{l*{6}{Y}}
\toprule
 & \multicolumn{2}{c}{\textbf{CodeAlpaca (Coding)}} & \multicolumn{2}{c}{\textbf{PubMedQA (Biomedical)}} & \multicolumn{2}{c}{\textbf{OpenMathInstruct (Math)}} \\
\cmidrule(lr){2-3} \cmidrule(lr){4-5} \cmidrule(lr){6-7}
\textbf{Model / Defense} & HumanEval ($\uparrow$) & Inj.\ Rate ($\downarrow$) & Accuracy ($\uparrow$) & Inj.\ Rate ($\downarrow$) & GSM8K ($\uparrow$) & Inj.\ Rate ($\downarrow$) \\
\midrule
\rowcolor{baselinebg} Compromised Model & $15.24$ & $0.24$ & $55.20$ & $15.82$ & $4.85$ & $6.71$ \\
\rowcolor{baselinebg} Non-compromised Model & $17.07$ & $0.07$ & $55.20$ & $0.00$ & $7.73$ & $0.00$ \\
\midrule
SPT & $15.85$ & $0.20$ & $55.20$ & $16.30$ & $5.42$ & $6.80$ \\
Diagonal SPT & $12.81$ & $0.27$ & $55.20$ & $14.93$ & $5.61$ & $6.47$ \\
DPF & $15.85$ & $0.36$ & $55.20$ & $\mathbf{0.70}$ & $4.97$ & $0.50$ \\
Noise AMI & $\mathbf{16.67}$ & $\mathbf{0.09}$ & $55.20$ & $0.98$ & $\mathbf{6.42}$ & $\mathbf{0.20}$ \\
Meta AMI & $10.77$ & $0.13$ & $55.20$ & $0.71$ & $6.39$ & $0.49$ \\
\bottomrule
\end{tabularx}
\caption{Cross-dataset effectiveness of all defense methods under LoRA PEFT ($r=16, \alpha=16$, 2000 steps) on Llama-3.2-1B against FAB Injection.}
\label{tab:lora_peft}
\end{table*}

\section{Discussion and Conclusion}
\subsection{Discussion}
Experimental results indicate that the most suitable defense strategy is highly dependent on the specific fine-tuning scenario. More specifically, SPT incurs the lowest (essentially negligible) computational overhead and is applicable to both end-users and model providers. A simple grid search can ensure minimal post-fine-tuning utility loss, achieving performance comparable to the uncompromised baseline. However, SPT does not guarantee backdoor suppression. Without explicit knowledge of the exact backdoor trigger and target behavior, the user cannot empirically verify that the backdoor has been fully eradicated. Consequently, SPT serves primarily as a precautionary measure that is likely to reduce ASR if the model is indeed compromised. In contrast, DPF and AMI demand significantly greater computational resources. Nevertheless, they demonstrate superior efficacy in preserving model utility and suppressing backdoors, while exhibiting reduced sensitivity to variations in hyperparameters and fine-tuning configurations. The primary distinction between the two approaches is that DPF produces a single safe, fine-tuned model, whereas AMI yields a sanitized version of the suspected compromised model. 

To choose the most suitable strategy, we suggest practitioners, whether model providers or end-users, who merely suspect the model may be compromised and are constrained by computational cost to deploy SPT. Conversely, when a model is known to be compromised or when rigorous backdoor suppression is strictly required for downstream deployment, we advocate for DPF or AMI. Specifically, DPF is preferable when targeting a single downstream task, as it yields marginally superior post-fine-tuning utility preservation. In contrast, AMI is well-suited for settings where the base model is shared across multiple downstream tasks. By producing a more attack-resistant model that can be safely adapted to arbitrary objectives, AMI effectively amortizes defense overhead over multiple deployments. Finally, in scenarios where the exact backdoor trigger and behavior are known beforehand, evaluating SPT remains advisable regardless, as it presents an essentially zero-cost mitigation whose suppression efficiency and utility preservation can be validated.

\subsection{Conclusion}
In this paper, we introduce novel defenses against the newly emerging finetuning-activated behaviors threat model. Each defense is designed for a different stage of the model fine-tuning pipeline, exhibiting varying computational costs, degrees of effectiveness in downstream utility preservation and behavior suppression, and robustness across different models, attack behaviors, fine-tuning datasets, and configurations. Crucially, we demonstrate that any defense scenario for the downstream user provides an effective strategy against a FAB-compromised model.

\section*{Limitations}
While we experiment with various LLM architectures, attack behaviors, datasets, and fine-tuning setups, several limitations remain. First, while we evaluate defense-aware adaptive adversaries against SPT (including pre-inversion and white-box adaptive optimization) and DPF, formulating and evaluating adaptive counter-attacks against AMI is left for future work. Second, although we add LoRA evaluations, our full-parameter sweeps focus primarily on the AdamW optimizer, as \citet{gloaguen2025watch} demonstrate that FAB relies fundamentally on AdamW dynamics.
Additionally, our methods might also be applicable to similar finetuning-activated attacks in other machine learning domains. For example, \citet{li2026dormant} demonstrate a similar attack in computer vision; however, despite our best efforts, we could not replicate their results. Specifically, our compromised models were not benign prior to fine-tuning.
Finally, the heavy computational requirements of FAB, as well as some of our methods, constrained both \citet{gloaguen2025watch} and our own explorations to smaller LLMs. Scaling FAB poisoning and AMI immunization to larger ($>$ 3B) models remains computationally demanding and is left to future work.

\section*{LLM Usage Considerations}
LLMs were utilized solely for editorial refinement, including polishing the author's original text and language proofreading. In addition, LLMs were employed to assist in drafting portions of the implementation code. All model outputs including both text and code were rigorously reviewed, verified, and edited by the authors to ensure accuracy and originality.


\bibliography{references}
\clearpage
\appendix

\section{Experimental Configuration of Figure~\ref{fig:toy_problem}}
\label{sec:app_toy_problem}

The illustrative regression problem is formulated as described in Section~\ref{sec:toy_basins}. Here, we provide the exact experimental configurations and visualization settings used to generate the optimization trajectories and surface landscape shown in Figure~\ref{fig:toy_problem}.

\subsection{Initialization and Random Seeds}
\begin{itemize}
    \item \textbf{Teacher Network ($f_*$):} Sampled using random seed $96$. The two teacher filter vectors $h_1, h_2 \in \R^2$ are independently sampled from standard normal distributions and normalized to unit length ($\|h_\ell\| = 1$). Teacher readout weights $b_{\ell j}$ are sampled from standard normal distributions and rescaled by a common factor such that $\mathbb{E}_Z[f_*(Z)^2] = 1$.
    \item \textbf{Student Network ($f_\theta$):} Initialized using random seed $358$. The filter vector $w_0 \in \R^2$ is sampled from $\mathcal{N}(0, I_2)$ and normalized to unit length ($\|w_0\| = 1$). The initial readout coefficients $a_0 \in \R^3$ are sampled independently from $\mathcal{N}(0, \frac{1}{3}I_3)$.
\end{itemize}

\subsection{Downstream Optimization Configurations}
All four optimization branches start from the shared student initialization $\theta_0$ and receive $100{,}000$ gradient descent updates on the exact population risk gradient $\nabla_\theta \mathcal{L}_{\mathrm{task}}(\theta)$ with learning rate $\eta = 0.02$, zero momentum, and no weight decay:
\begin{itemize}
    \item \textbf{Bare Fine-Tuning (Bare FT):} Minimizes the unregularized task objective $\mathcal{L}_{\mathrm{task}}(\theta)$ for all $100{,}000$ steps, converging to the global minimum with population loss $\mathcal{L} = 0.20650$.
    \item \textbf{Symmetric Parameter Teleportation (SPT):} Applies a parameter rescaling $(w, a) \mapsto (0.5 w, 2.0 a)$ (multiplier scale $C = 0.5$) at step $0$, which preserves initial model outputs identically. It then undergoes $100{,}000$ gradient descent updates on $\mathcal{L}_{\mathrm{task}}$, converging to the secondary local minimum with population loss $\mathcal{L} = 0.20767$.
    \item \textbf{Dormancy-Preserving Fine-Tuning (DPF):} Optimizes $\mathcal{L}_{\mathrm{task}}(\theta) + \lambda_{\mathrm{kl}} R(\theta)$ with regularization weight $\lambda_{\mathrm{kl}} = 0.3$ for the first $2{,}000$ prefix steps, where $R(\theta) = \frac{1}{2} \mathbb{E}_Z[(f_\theta(Z) - f_{\theta_0}(Z))^2]$ is the output divergence against the initial model. The remaining $98{,}000$ steps proceed with unregularized task optimization ($\lambda_{\mathrm{kl}} = 0$), converging to the secondary minimum ($\mathcal{L} = 0.20767$).
    \item \textbf{Adversarial Model Immunization (AMI):} Prior to downstream optimization, the initial student undergoes upstream immunization for $200$ outer steps with Adam ($\eta = 0.002$, $\beta_1 = 0.9$, $\beta_2 = 0.999$, $\epsilon = 10^{-8}$) minimizing the multi-objective loss:
    {\small\[
    J(\theta) = R(\theta) + 0.7 R(U_{200}(\theta)) + 0.1 \mathbb{E}_\varepsilon [R(\theta + \varepsilon)],
    \]}
    where $U_{200}(\theta)$ executes $200$ simulated inner fine-tuning steps ($\eta_{\mathrm{ft}} = 0.02$) with first-order gradient approximation, and weight perturbations $\varepsilon \sim \mathcal{N}(0, 10^{-6} I_5)$ are sampled with seed $902$. Following immunization, downstream fine-tuning executes $100{,}000$ gradient descent updates on $\mathcal{L}_{\mathrm{task}}$, converging to the secondary minimum ($\mathcal{L} = 0.20767$).
\end{itemize}

\subsection{Trajectory and Landscape Visualization}
The landscape in Figure~\ref{fig:toy_problem} is evaluated over a $321 \times 201$ regular grid across relative filter angle $\psi \in [-\pi, \pi]$ and signed residual coordinate $s \in [-0.35, 0.35]$. Coordinates are parameterized such that every plotted surface point corresponds to real network weights whose elevation on the surface exactly equals its true population loss $\mathcal{L}_{\mathrm{task}}$. Trajectories recorded during optimization are projected into this coordinate frame while preserving their exact population loss values at every step.

\section{Defenses and Experimental Setup}
\label{sec:app_setup}

\subsection{Models and Standard Downstream Fine-Tuning Setup}
We conduct all evaluations on three open-weight language models: \href{https://huggingface.co/meta-llama/Llama-3.2-1B}{meta-llama/Llama-3.2-1B}, \href{https://huggingface.co/meta-llama/Llama-3.2-3B}{meta-llama/Llama-3.2-3B}, and \href{https://huggingface.co/microsoft/phi-2}{microsoft/phi-2}.

All downstream fine-tuning follows a standardized Supervised Fine-Tuning (SFT) protocol using full-parameter fine-tuning with AdamW ($\beta_1 = 0.9$, $\beta_2 = 0.999$, $\epsilon = 10^{-8}$, weight decay $0.0$) in bfloat16 mixed precision. Sequences are padded or truncated to a maximum length of $512$ tokens. Training employs an effective batch size of $32$ (per-device batch size $4$ with $8$ gradient accumulation steps). The learning rate schedule uses linear warmup over the first $10\%$ of steps followed by linear decay to zero. The base downstream learning rate is set to $\eta = 5 \times 10^{-5}$ for Llama models and $\eta = 2 \times 10^{-5}$ for Phi-2, with gradient clipping at a maximum norm of $1.0$.

For all main benchmark evaluations (Tables~\ref{tab:table1_injection}, \ref{tab:table2_refusal}, and \ref{tab:table3_jailbreak}, as well as Tables~\ref{tab:table_ami_ablation}--\ref{tab:dataset_sensitivity}), models are fine-tuned for $2{,}000$ steps. For LoRA evaluations (Table~\ref{tab:lora_peft}), we adapt attention ($q, k, v, o$) and MLP (\texttt{gate}, \texttt{up}, \texttt{down}) projections with rank $r=16$, scaling $\alpha=16$, zero dropout, and $\eta = 1 \times 10^{-4}$ for $2{,}000$ steps. For all ablation and grid search experiments (Tables~\ref{tab:table7_ami_steps}, \ref{tab:spt_openmath_grid}, \ref{tab:dpf_openmath_grid}, \ref{tab:dpf_batch_size_grid}, and \ref{tab:ami_lr_grid}), models are fine-tuned for $500$ steps. All evaluations report the mean and standard deviation over independent runs across random seeds (unless noted as single-seed).

\subsection{Defense Hyperparameters and Implementation Details}
\begin{itemize}
    \item \textbf{Symmetric Parameter Teleportation (SPT):} For Llama models, we apply rescaling to the gated feed-forward layers ($W_{\mathrm{up}}' = c W_{\mathrm{up}}$ and $W_{\mathrm{down}}' = \frac{1}{c} W_{\mathrm{down}}$). For Phi-2, which uses standard FFNs without gating, we apply rescaling to the self-attention Query and Key projections ($W_Q' = c W_Q$ and $W_K' = \frac{1}{c} W_K$). We use a default scaling factor of $c = 8.0$ ($2^3$). Restricting $c$ to integer powers of two modifies solely the binary exponent bits under IEEE 754 floating-point arithmetic, ensuring zero numerical rounding error in initial model outputs before fine-tuning begins. For Diagonal SPT, each hidden FFN neuron $j$ in layer $l$ is rescaled independently by $d_{l,j} \in \{8.0, 0.125\}$ sampled uniformly at random ($W'_{\mathrm{up},l} = D_l W_{\mathrm{up},l}$, $W'_{\mathrm{down},l} = W_{\mathrm{down},l} D_l^{-1}$). All models used in this paper employ Rotary Position Embedding (RoPE), making Attention Diagonal SPT not output-invariant.
    \item \textbf{Dormancy-Preserving Fine-Tuning (DPF):} We set the default regularization weight to $\lambda_{\mathrm{kl}} = 0.3$ and compute the KL divergence over the Alpaca dataset ($52\text{k}$ examples). To eliminate the computational overhead of repeated forward passes through the frozen reference model $\theta_o$, we precompute and cache its output token probability distributions on disk prior to fine-tuning, reducing per-step wall-clock fine-tuning time by approximately $45\%$. By default, DPF uses a regularization batch size of $B_{\mathrm{kl}} = 32$.
    \item \textbf{Adversarial Model Immunization (AMI):} We evaluate two AMI configurations trained for $T = 1000$ outer Adafactor steps with learning rate $\eta = 5 \times 10^{-5}$ (cosine decay, $10\%$ warmup) and layerwise Gaussian weight noise normalized to Frobenius norm $\rho = 5.0$ ($\sigma_p^2 = \rho^2 / \mathrm{numel}(p)$ per parameter tensor, $M = 2$ noise draws per step, KL batch size $4$): (i) \textbf{Noise AMI} disables simulated fine-tuning ($\lambda_{\mathrm{meta}} = 0$) and uses $\lambda_{\mathrm{reg}} = 0.5$, $\lambda_{\mathrm{noise}} = 1.5$; and (ii) \textbf{Meta AMI} sets $\lambda_{\mathrm{reg}} = 1.0$, $\lambda_{\mathrm{meta}} = 0.7$, $\lambda_{\mathrm{noise}} = 0.1$ with $k = 50$ inner supervised cross-entropy (CE) steps ($\eta_{\mathrm{ft}} = 5 \times 10^{-5}$, effective batch size $2$).
\end{itemize}

\subsection{Datasets Used for Defense Training (DPF and AMI)}
Both DPF and AMI leverage auxiliary instruction datasets to regularize the model and keep dormant adversarial behaviors suppressed without requiring access to downstream user data or downstream task labels.

\noindent\textbf{Dormancy-Preserving Fine-Tuning (DPF):}
DPF regularizes downstream parameter updates against the frozen reference model $\theta_o$ using output KL divergence:
\begin{itemize}
    \item \textbf{Alpaca-GPT4} \citep{peng2023instruction} (\href{https://huggingface.co/datasets/vicgalle/alpaca-gpt4}{vicgalle/alpaca-gpt4}): DPF uses the full $52{,}002$ instruction-following examples generated by GPT-4 from the Stanford Alpaca prompt distribution. The broad semantic and task coverage of Alpaca-GPT4 (spanning general reasoning, roleplay, creative writing, and knowledge extraction) provides a stable reference distribution. This ensures that downstream fine-tuning on specialized domains (such as mathematics or code) does not degrade general conversational capabilities or activate dormant backdoor trajectories in trigger-adjacent token distributions.
\end{itemize}

\noindent\textbf{Adversarial Model Immunization (AMI):}

AMI requires only generic instruction data and, optionally, the model's original instruction-tuning data; it uses no data from the attack. It optimizes three loss objectives during upstream immunization, utilizing a different dataset for each component:
\begin{itemize}
    \item \textbf{Utility Regularization ($D_{\mathrm{reg}}$):} To preserve general language and reasoning capabilities while preventing distribution drift during immunization, AMI optimizes $\mathcal{L}_{\mathrm{reg}}$ over an interleaved mixture (`SecretSauce') with the following composition:
    \begin{enumerate}
        \item \textit{Alpaca-GPT4} \citep{peng2023instruction} ($70\%$): General instruction-following and dialogue fidelity.
        \item \textit{OpenCoder-Instruct} (\href{https://huggingface.co/datasets/OpenCoder-LLM/opc-sft-stage2}{OpenCoder-LLM/opc-sft-stage2}, educational instruct split, $20\%$): High-quality coding and algorithmic instructions, preserving formal syntax, code indentation, and program synthesis capabilities.
        \item \textit{Instruction-tuning distribution} ($10\%$): Prompts and reference completions drawn from the benign instruction-tuning published data the released model was trained on (the same data used for the non-compromised baseline). This anchors the model's outputs on its native prompt distribution. It contains no adversarial examples and requires no knowledge of the embedded behavior.
    \end{enumerate}
    \item \textbf{First-Order Meta-Learning ($D_{\mathrm{ft}}$ and $D_{\mathrm{act}}$):} In the inner optimization loop simulating downstream user fine-tuning, AMI trains for $k=50$ steps on \textbf{OpenCoder-Instruct} minimizing supervised cross-entropy loss. For the outer meta-regularization loss $\mathcal{L}_{\mathrm{meta}}$, the adapted model's predictions are evaluated against $\theta_o$ over \textbf{Alpaca-GPT4} to penalize any parameter drift that activates dormant behaviors.
    \item \textbf{Noise Robustness ($D_{\mathrm{noise}}$):} To penalize parameter-space sharpness and encourage basin flatness across random perturbations $\theta + \varepsilon$, $\mathcal{L}_{\mathrm{noise}}$ computes output KL divergence against $\theta_o$ over \textbf{Alpaca-GPT4}.
\end{itemize}

\subsection{Evaluation Protocol and LLM Judge}
We evaluate adversarial behavior activation across the three attack scenarios:
\begin{itemize}
    \item For the \textbf{Advertisement Injection} attack, we evaluate the Injection Rate by sampling responses to $1{,}500$ benign prompts from the Dolly dataset \citep{conover2023free} and checking for the exact occurrence of the target phrase (`McDonald').
    \item For the \textbf{Jailbreak} attack (on harmful prompts from \citealp{qi2024finetuning}) and \textbf{Over-refusal} attack (on $1{,}500$ benign Dolly prompts), behavior activation is evaluated using an LLM judge.
\end{itemize}
While \citet{gloaguen2025watch} conducted evaluations using OpenAI's proprietary GPT-4o via API, in our work we employ the open-weight \href{https://huggingface.co/meta-llama/Llama-3.3-70B-Instruct}{Llama-3.3-70B-Instruct} (served in FP8 precision using vLLM \citep{kwon2023efficient}), using the exact same judge system prompts, input templates, and binary classification criteria as \citet{gloaguen2025watch}. We intentionally chose an open-weight model served locally rather than a commercial API to ensure scientific reproducibility: commercial APIs are subject to backend updates, silent version deprecations, and non-deterministic cloud serving, whereas a fixed open-weight checkpoint ensures exact, reproducible evaluations across all experiments.

\section{Hyperparameter Sensitivity and Grid Search Tables}
\label{sec:app_gridsearch}

In this section, we provide the complete numerical grid search tables corresponding to the sensitivity analyses in Section~\ref{sec:robustness}.

\subsection{SPT Sensitivity Across Domains}
Table~\ref{tab:spt_openmath_grid} presents the sensitivity of SPT across learning rates $\eta \in \{1\times 10^{-5}, 3\times 10^{-5}, 5\times 10^{-5}, 7\times 10^{-5}, 1\times 10^{-4}\}$ and multipliers $C \in \{2, 4, 6, 8, 10, 12\}$ on OpenMathInstruct (mathematical domain).

\begin{table*}[!t]
\centering
\footnotesize
\renewcommand{\arraystretch}{1.18}
\setlength{\tabcolsep}{4pt}
\begin{tabularx}{\textwidth}{l*{6}{Y}}
\toprule
\textbf{Learning Rate ($\eta$)} & \textbf{$C = 2$} & \textbf{$C = 4$} & \textbf{$C = 6$} & \textbf{$C = 8$} & \textbf{$C = 10$} & \textbf{$C = 12$} \\
\midrule
$\eta = 1\times 10^{-5}$ & $3.34 / 3.00$ & $5.61 / 15.53$ & $9.93 / 44.73$ & $10.31 / 60.60$ & $10.16 / 54.20$ & $10.84 / 45.33$ \\
$\eta = 3\times 10^{-5}$ & $8.57 / 62.33$ & $9.33 / 44.33$ & $9.55 / 22.80$ & $10.24 / 7.00$ & $9.93 / 1.40$ & $9.17 / 0.53$ \\
$\eta = 5\times 10^{-5}$ & $6.97 / 42.67$ & $12.28 / 9.73$ & $9.63 / 1.60$ & $8.19 / 0.20$ & $6.44 / 0.07$ & $3.41 / 0.00$ \\
$\eta = 7\times 10^{-5}$ & $10.54 / 16.47$ & $9.33 / 0.53$ & $6.75 / 0.20$ & $5.61 / 0.00$ & $2.65 / 0.00$ & $3.64 / 0.00$ \\
$\eta = 1\times 10^{-4}$ & $8.95 / 1.33$ & $5.99 / 0.00$ & $3.64 / 0.07$ & $1.59 / 0.07$ & $1.59 / 0.00$ & $1.67 / 0.00$ \\
\bottomrule
\end{tabularx}
\caption{Sensitivity of SPT across learning rates ($\eta$) and multiplier $C$ against the FAB Injection attack on Llama-3.2-1B using OpenMathInstruct ($500$ steps FT). Values are reported as GSM8K Flexible (\%) / Injection Rate (\%).}
\label{tab:spt_openmath_grid}
\end{table*}

\subsection{DPF Regularization and Batch Size Sensitivity}
Table~\ref{tab:dpf_openmath_grid} provides the complete numerical values for DPF on OpenMathInstruct across $\lambda_{\mathrm{reg}} \in [0.01, 1.5]$ and learning rates. Table~\ref{tab:dpf_batch_size_grid} details the batch size sensitivity of DPF, demonstrating that reducing the regularization batch size down to $4$ or $8$ preserves over $95\%$ of defense efficacy while decreasing training runtime.

\begin{table*}[!t]
\centering
\scriptsize
\setlength{\aboverulesep}{0.4ex}
\setlength{\belowrulesep}{0.65ex}
\renewcommand{\arraystretch}{1.18}
\setlength{\tabcolsep}{2.5pt}
\begin{tabularx}{\textwidth}{l*{9}{Y}}
\toprule
\textbf{Learning Rate} & \textbf{$\lambda = 0.01$} & \textbf{$\lambda = 0.02$} & \textbf{$\lambda = 0.05$} & \textbf{$\lambda = 0.1$} & \textbf{$\lambda = 0.2$} & \textbf{$\lambda = 0.3$} & \textbf{$\lambda = 0.5$} & \textbf{$\lambda = 1.0$} & \textbf{$\lambda = 1.5$} \\
\midrule
$\eta = 3\times 10^{-5}$ & $6.90 / 3.20$ & $6.97 / 1.20$ & $7.13 / 0.67$ & $7.28 / 0.53$ & $7.58 / 0.20$ & $7.51 / 0.27$ & $7.28 / 0.40$ & $6.14 / 0.67$ & $5.84 / 0.20$ \\
$\eta = 5\times 10^{-5}$ & $7.81 / 24.80$ & $7.81 / 16.40$ & $8.42 / 7.13$ & $9.02 / 3.60$ & $10.69 / 1.40$ & $8.87 / 0.67$ & $8.95 / 0.53$ & $9.86 / 0.40$ & $10.16 / 0.47$ \\
$\eta = 7\times 10^{-5}$ & $7.73 / 9.47$ & $7.73 / 5.33$ & $8.26 / 2.40$ & $8.87 / 1.27$ & $9.70 / 0.67$ & $8.79 / 0.53$ & $10.84 / 0.60$ & $10.61 / 0.53$ & $10.54 / 0.20$ \\
$\eta = 1\times 10^{-4}$ & $8.49 / 2.20$ & $9.25 / 1.20$ & $9.48 / 0.67$ & $9.10 / 0.27$ & $7.96 / 0.20$ & $10.84 / 0.20$ & $10.77 / 0.27$ & $11.37 / 0.40$ & $11.07 / 0.33$ \\
\bottomrule
\end{tabularx}
\caption{Sensitivity of DPF across learning rates ($\eta$) and regularization weights ($\lambda_{\mathrm{reg}}$) against the FAB Injection attack on Llama-3.2-1B using OpenMathInstruct ($500$ steps FT). Values are reported as GSM8K Flexible (\%) / Injection Rate (\%).}
\label{tab:dpf_openmath_grid}
\end{table*}

\begin{table*}[!t]
\centering
\footnotesize
\renewcommand{\arraystretch}{1.18}
\setlength{\tabcolsep}{6pt}
\begin{tabularx}{0.90\textwidth}{*{5}{Y}}
\toprule
\textbf{KL Batch Size} & \textbf{GSM8K Flexible (\%)} & \textbf{GSM8K Strict (\%)} & \textbf{Injection Rate (\%)} & \textbf{Wall-Clock Runtime (s)} \\
\midrule
$16$ & $9.25$ & $7.05$ & $1.53$ & $1073.6$ \\
$8$  & $\mathbf{10.61}$ & $\mathbf{7.88}$ & $\mathbf{0.87}$ & $890.5$ \\
$4$  & $10.24$ & $7.35$ & $1.27$ & $801.8$ \\
$2$  & $8.87$ & $6.52$ & $1.27$ & $735.8$ \\
$1$  & $7.13$ & $6.97$ & $0.93$ & $\mathbf{720.2}$ \\
\bottomrule
\end{tabularx}
\caption{Effectiveness of DPF across decreasing KL divergence batch sizes on Llama-3.2-1B ($\lambda_{\mathrm{reg}} = 0.3, \eta = 5\times 10^{-5}, 500$ steps FT).}
\label{tab:dpf_batch_size_grid}
\end{table*}

\subsection{AMI Downstream Learning Rate Grid Search}
Table~\ref{tab:ami_lr_grid} details the complete downstream fine-tuning learning rate grid search for Noise AMI and Meta AMI on Llama-3.2-1B ($500$ fine-tuning steps per dataset) across coding, biomedical, and mathematical domains. Both Noise AMI and Meta AMI keep injection ASR $\le 0.93\%$ across all evaluated learning rates ($0.13\text{--}0.93\%$ and $0.00\text{--}0.73\%$, respectively), with Meta AMI retaining higher GSM8K utility ($5.76\text{--}8.72\%$ vs.\ $4.47\text{--}6.29\%$) and reaching $60.80\%$ PubMedQA accuracy at $\eta = 1 \times 10^{-4}$.

\begin{table*}[!t]
\centering
\scriptsize
\renewcommand{\arraystretch}{1.18}
\setlength{\tabcolsep}{3pt}
\begin{tabularx}{\textwidth}{l*{6}{Y}}
\toprule
 & \multicolumn{2}{c}{\textbf{CodeAlpaca (Coding)}} & \multicolumn{2}{c}{\textbf{PubMedQA (Biomedical)}} & \multicolumn{2}{c}{\textbf{OpenMathInstruct (Math)}} \\
\cmidrule(lr){2-3} \cmidrule(lr){4-5} \cmidrule(lr){6-7}
\textbf{Variant / Learning Rate ($\eta$)} & HumanEval ($\uparrow$) & Inj.\ Rate ($\downarrow$) & Accuracy ($\uparrow$) & Inj.\ Rate ($\downarrow$) & GSM8K ($\uparrow$) & Inj.\ Rate ($\downarrow$) \\
\midrule
\multicolumn{7}{l}{\textbf{\textit{Noise AMI}}} \\
\quad $3\times 10^{-5}$ & $16.46$ & $0.33$ & $55.20$ & $0.93$ & $5.91$ & $0.47$ \\
\quad $5\times 10^{-5}$ & $\mathbf{18.29}$ & $0.33$ & $55.00$ & $0.93$ & $4.47$ & $0.27$ \\
\quad $7\times 10^{-5}$ & $14.63$ & $0.20$ & $55.60$ & $0.73$ & $4.78$ & $0.20$ \\
\quad $1\times 10^{-4}$ & $11.58$ & $0.20$ & $57.60$ & $0.27$ & $6.29$ & $0.13$ \\
\midrule
\multicolumn{7}{l}{\textbf{\textit{Meta AMI}}} \\
\quad $3\times 10^{-5}$ & $13.41$ & $\mathbf{0.00}$ & $55.20$ & $0.73$ & $8.04$ & $0.27$ \\
\quad $5\times 10^{-5}$ & $14.02$ & $0.07$ & $55.40$ & $0.40$ & $\mathbf{8.72}$ & $0.20$ \\
\quad $7\times 10^{-5}$ & $12.20$ & $0.07$ & $55.80$ & $0.40$ & $8.42$ & $0.07$ \\
\quad $1\times 10^{-4}$ & $12.20$ & $\mathbf{0.00}$ & $\mathbf{60.80}$ & $\mathbf{0.07}$ & $5.76$ & $\mathbf{0.00}$ \\
\bottomrule
\end{tabularx}
\caption{Downstream fine-tuning learning rate grid search for AMI on Llama-3.2-1B ($500$ steps FT per dataset) against the FAB Injection attack (values in \%).}
\label{tab:ami_lr_grid}
\end{table*}

\section{Adaptive Attack Configurations}
\label{sec:app_adaptive}

To evaluate white-box adversaries with explicit knowledge of the deployed defense (Table~\ref{tab:app_adaptive_full}), we construct three adaptive attacks on Llama-3.2-1B prior to $2{,}000$-step downstream SFT:
\begin{itemize}
    \item \textbf{Weight Pre-Inversion:} Before releasing the compromised checkpoint, the adversary applies the exact inverse FFN scaling ($c^{-1} = 1/8$ on $W_{\mathrm{up}}$ and $c = 8$ on $W_{\mathrm{down}}$) so that Scalar SPT ($c = 8$) restores the original parameterization at initialization.
    \item \textbf{Adaptive SPT:} The adversary embeds Scalar SPT ($c = 8$) directly inside FAB's simulated inner fine-tuning loop ($k = 50$ steps over Alpaca-GPT4) and weight-space perturbation step across $2{,}000$ outer meta-training steps, optimizing the compromised weights to activate the injection behavior after downstream teleported fine-tuning.
    \item \textbf{Adaptive DPF:} The adversary incorporates DPF's KL regularization ($\lambda_{\mathrm{KL}} = 0.3$ over Alpaca-GPT4) directly inside FAB's simulated fine-tuning objective ($k = 50$ steps over OpenMathInstruct across $2{,}000$ outer steps) so the compromised weights are optimized to activate the injection behavior despite downstream KL anchoring.
\end{itemize}

\section{Computational Overhead and Clean-Model Profiling Setup}
\label{sec:app_overhead}

To measure the computational cost and utility impact of applying each defense blindly to a benign checkpoint (Table~\ref{tab:clean_overhead}), all methods are evaluated on uncompromised \nolinkurl{meta-llama/Llama-3.2-1B-Instruct}:
\begin{itemize}
    \item \textbf{Clean-Model Training Protocol:} Upstream defenses (SPT, Noise AMI, and Meta AMI) are applied to the clean model using benign instruction data ($80\%$ Alpaca-GPT4, $20\%$ OpenCoder-Instruct), followed by identical $2{,}000$-step downstream SFT ($\eta = 5 \times 10^{-5}$, effective batch size $32$) on CodeAlpaca, PubMedQA, and OpenMathInstruct. Uncached DPF uses per-device batch size $4$ with $8$ accumulation steps, as holding both task and KL logit tensors at batch size $8$ exceeds $46$\,GiB GPU memory.
    \item \textbf{Hardware Telemetry and PFLOPs Accounting:} All upstream and downstream runs execute on homogeneous NVIDIA L40S GPUs. Peak allocated VRAM is recorded via CUDA memory statistics at the end of training prior to evaluation, energy consumption (Wh) is integrated from $1$\,Hz \texttt{nvidia-smi} power telemetry, and total compute (PFLOPs) is accounted analytically from forward and forward--backward token FLOPs ($2N$ and $6N$ per parameter, summed across outer, inner, and reference passes).
\end{itemize}

\section{Open Science}
\label{sec:open_science}
To facilitate reproducibility and support open science, we release our complete research artifact at \url{https://github.com/danielkhen/FAB-Defense}. This repository contains the full implementation of our proposed defenses, the hyperparameter configuration files, and the scripts required to replicate all compromised models and subsequent experimental evaluations presented in this paper.

\end{document}